\ifx\pdftexversion\undefined\else
\pdfoutput=1
\fi
\PassOptionsToPackage{dvipsnames,svgnames,table}{xcolor}
\documentclass[10pt]{article}
\usepackage{release_template}

\usepackage{xspace}
\usepackage{url}
\usepackage{graphicx}
\usepackage{algorithm}
\usepackage{algpseudocode}
\usepackage{placeins}
\usepackage{tabularx}
\usepackage{xltabular}
\usepackage[bookmarks=true]{hyperref}

\newcommand{\methodoverviewwidth}{\textwidth}
\newcommand{\methodoverviewafter}{\vspace{-8pt}}
\newcommand{\name}{\textit{SPC}\xspace}

\let\cite\citep

\setsinglecolfigurewidth{0.72\textwidth}

\title{Semi-Privileged Critics for Real-World RL}
\renewcommand{\papershorttitle}{Semi-Privileged Critics for Real-World RL}

\author{%
  \authorlink{https://himanshusingh.ai/}{Himanshu Gaurav Singh}\textsuperscript{1,2*}\hspace{2em}%
  \authorlink{https://www.fazalmittu.com/}{Fazal Mittu}\textsuperscript{1*}\hspace{2em}%
  \authorlink{https://people.eecs.berkeley.edu/~pabbeel/}{Pieter Abbeel}\textsuperscript{1,2}\\[3pt]%
  \authorlink{https://people.eecs.berkeley.edu/~malik/}{Jitendra Malik}\textsuperscript{1,2$\dagger$}\hspace{2em}%
  \authorlink{https://people.eecs.berkeley.edu/~kanazawa/}{Angjoo Kanazawa}\textsuperscript{1,2$\dagger$}\hspace{2em}%
  \authorlink{https://abhishekunique.github.io/}{Abhishek Gupta}\textsuperscript{2,3$\dagger$}%
}
\paperaffiliations{%
  \textsuperscript{1}University of California, Berkeley\qquad%
  \textsuperscript{2}Amazon, FAR\qquad%
  \textsuperscript{3}University of Washington%
}
\papernotes{%
  \textsuperscript{*}Core contributors.\quad%
  \textsuperscript{$\dagger$}Equal co-advising.%
}

\hypersetup{
  pdftitle={Semi-Privileged Critics for Real-World RL},
  pdfauthor={Himanshu Gaurav Singh, Fazal Mittu, Pieter Abbeel, Jitendra Malik, Angjoo Kanazawa, Abhishek Gupta}
}

\begin{document}
\raggedbottom
\maketitle

\vspace{-2pt}
\paperteaser[1.08\textwidth]{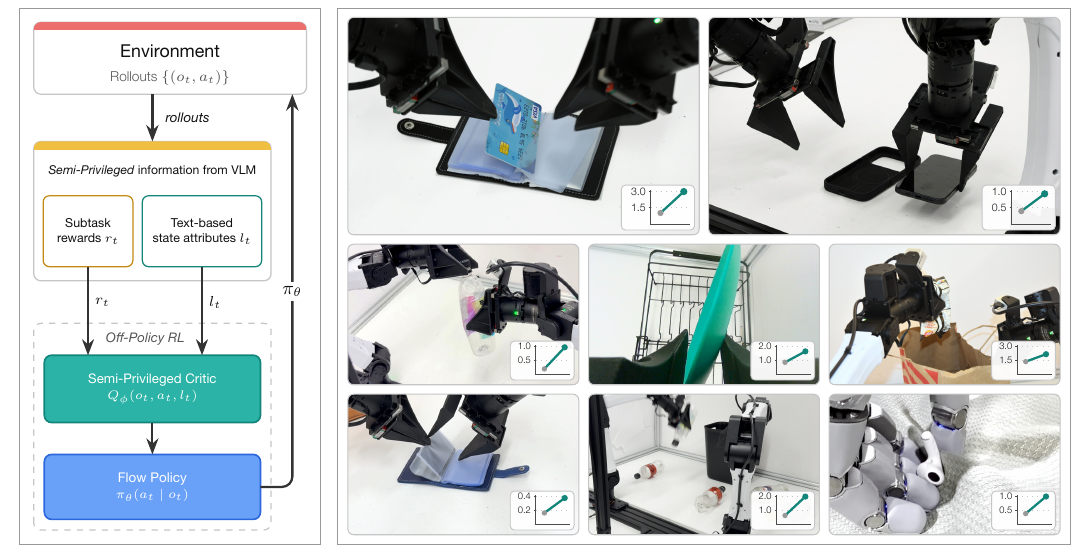}{%
  \textbf{High-throughput contact-rich manipulation using RL with Semi-Privileged Critics (\name).}
  \emph{Left:} \name uses a frontier VLM to annotate real-world rollouts with intermediate binary milestone rewards $r_t$ and text-based high-level state attributes $l_t$, enabling off-policy RL on long-horizon, contact-rich tasks. \emph{Right:} We demonstrate SPC on the following tasks in the real world: Top row: \textit{Take a credit card out of a card holder} and \textit{Install a phone into a protective case}. Middle row: \textit{Unscrew a bottle cap}, \textit{Load dishes into a dishrack}, \textit{Place snacks into a paper bag}. Bottom row: \textit{Take multiple credit cards out of a card holder}, \textit{Clean up empty bottles from a table into a bin}. \textit{Pickup Airpods (sim-to-real)} (bottom-right) with a monocular, multi-fingered robot with touch sensing uses SPC in a high-fidelity simulator. Insets show throughput in completions per minute for the base policy (gray) and after RL with \name (teal).
}{fig:teaser}

\vspace{-10pt}
\begin{abstract}
We introduce RL with Semi-Privileged Critics (\name), which uses a
frontier Vision-Language Model not only to assign
intermediate rewards, but also to supply asymmetric state conditioning for
critic learning in real-world off-policy reinforcement learning. \name proposes to use frontier VLMs to extract
two signals for the critic: (i)~binary intermediate rewards upon verified
subtask completions, and (ii)~text-based high-level state attributes relevant to task progress that are
appended exclusively to the critic input. Intermediate rewards simplify credit assignment by shortening the
horizons over which TD learning must bootstrap, while the state attributes
simplify value estimation by supplying features that the critic would otherwise have
to learn in latent space by predicting TD targets from raw observations. We
find that this \emph{semi-privileged} information substantially improves real-world RL. Across a suite of long-horizon,
contact-rich manipulation tasks, including loading dishes into a dishrack,
extracting credit cards from thin card holders, installing phones into protective
cases, cleaning up a table, and unscrewing bottle caps, \name improves success rates and increases execution
throughput by 2.64x on average. Video results and additional details can be found at \href{https://spc-rl.github.io}{\nolinkurl{spc-rl.github.io}}.
\end{abstract}
\clearpage

\section{Introduction}
Off-policy reinforcement learning in the real world promises sample-efficient, autonomous improvement of robot policies, surpassing the ceilings imposed by imitation or simulation. Off-policy RL, however, remains challenging for complex real-world manipulation. Specifically, off-policy RL suffers from two coupled bottlenecks of temporal-difference (TD) learning: long-horizon credit assignment under sparse rewards, and value-function approximation from raw observations~\cite{sutton1998reinforcement,van2018deep}. In this paper, we present an approach that uses fine-grained visual understanding of frontier multimodal agents to overcome these bottlenecks for off-policy RL in the real world.

Prior work in simulation has shown that intermediate rewards can guide exploration~\cite{shaping} and that giving critics access to the full simulator state can improve vision-based policies~\cite{asymmetric}. Both of these signals rely on privileged information readily available inside a simulator, but not in the real world. In this paper, we extract analogous signals for real-world RL by running a frontier VLM on robot trajectories: (a) for intermediate rewards, the VLM segments each trajectory into predetermined subtasks and assigns a binary reward upon each completion; and (b) in place of full simulator state, it extracts text-based high-level state attributes from each observation and provides them to the critic as cues about task progress.

Intermediate rewards simplify credit assignment by shortening the horizons over which TD learning has to bootstrap. The state attributes, meanwhile, simplify value estimation by supplying information the critic would otherwise have to learn in latent space by predicting target-Q values from raw observations. While these signals are less rich than those derived from full state available in simulation, we find that this \textit{semi-privileged} information can still significantly improve real-world RL on long-horizon, contact-rich manipulation tasks---improving policy throughput by 2.64x on average on tasks such as loading dishes into a dishrack, extracting credit cards from thin card holders, installing phones into protective cases, cleaning up a table, and unscrewing bottle caps. We call our approach RL with \textbf{Semi-Privileged Critics}.

\providecommand{\methodoverviewwidth}{.86\textwidth}
\providecommand{\methodoverviewafter}{}
\begin{figure*}[!t]
  \centering
  \includegraphics[width=\methodoverviewwidth]{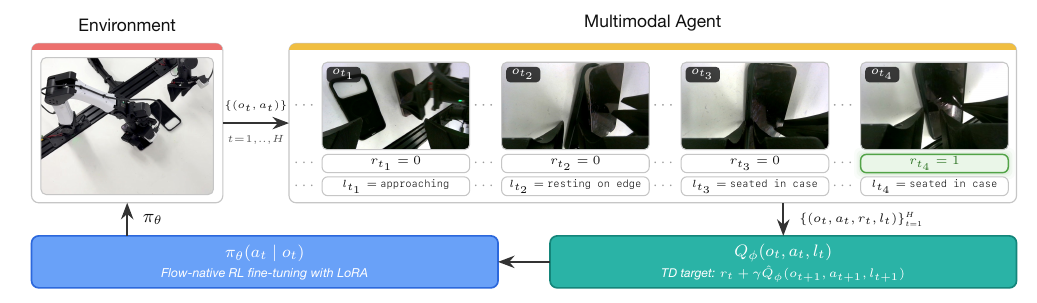}
  \caption{\textbf{Overview of \name on real-world phone case installation task.}
  Rollouts are annotated by a frontier VLM
  with intermediate binary milestone rewards $r_t \in \{0,1\}$ and
  high-level, text-based, task-progress relevant state attributes $l_t \in \mathcal{L}$ (e.g., \{\emph{approaching}, \emph{resting on edge}, \emph{seated in case}\}). These
  signals train and condition the privileged critic $Q_\phi(o_t, a_t, l_t)$,
  which guides off-policy flow-native updates to the actor
  $\pi_\theta(a_t \mid o_t)$ deployed in the environment.}
  \label{fig:method-overview}
  \methodoverviewafter
\end{figure*}

Unlocking the full benefit of these richer signals also requires using the right algorithmic framework for real-world RL finetuning. Many popular real-world RL stacks rely on residual-, edit- or steering-based architectures, where a separate network takes observations and a frozen base policy's actions to predict a \textit{correction}~\cite{resfit,rlt} to the base action or steer the diffusion noise input to the base policy~\cite{dsrl}. While simple, this formulation constrains the expressiveness of the finetuned policy, limiting its ability to learn complex, multimodal adjustments on contact-rich tasks. Instead, we adopt recent \textit{flow-native} RL finetuning methods~\cite{qf3,ogpo,shi2026flowdpg, yang2023policy} paired with Low-Rank Adaptation~\cite{lora}, and show that they substantially outperform residual-based approaches. In Section~\ref{sec:baseline-comparison}, we show that flow-native RL also leads to smoother, lower-jerk behaviors than other finetuning algorithms.

Paired with our real-world RL system, \name improves success rate and throughput across our suite of challenging, long-horizon, contact-rich manipulation tasks. Our results demonstrate that pairing straightforward frontier-VLM supervision with flow-native RL provides a path to scale real-world RL for high-throughput, dexterous manipulation.

\section{Method}
Our goal is to scale real-world RL to long-horizon,
contact-rich manipulation tasks. Because physical interaction is expensive,
practical real-world RL systems rely on off-policy algorithms to maximize sample
efficiency. Off-policy deep RL, however, is
notoriously brittle due to the \emph{deadly triad} of function approximation,
bootstrapping, and off-policy updates~\cite{sutton1998reinforcement,van2018deep}.
Specifically, errors in value-function approximation from high-dimensional raw
observations make temporal-difference (TD) targets noisy; when horizons are
long and rewards are terminal, TD learning must bootstrap over long chains,
causing this noise to further compound and destabilize both critic and
policy learning.

Notably, these same off-policy algorithms are often much easier to work with
on simulation benchmarks than in the real world.
Beyond the availability of cheap interaction data, simulation offers two
structural advantages, derived from the availability of the ground-truth state, that directly mitigate
the deadly triad: (a)~intermediate rewards that anchor TD targets and shorten
the effective credit-assignment horizon, and (b)~asymmetric critics conditioned
on privileged state~\cite{asymmetric} that simplify value-function
approximation. Neither signal is directly accessible for visuomotor policy
learning in the real world. Our key insight is that a frontier Vision-Language
Model (VLM) operating over robot rollouts can supply
such information to the learning process as \emph{semi-privileged}
supervision. Alongside intermediate rewards, the VLM supplies text-based high-level state attributes that the critic would otherwise have to infer from pixels by minimizing TD error.
Crucially, we can compute these signals in \emph{hindsight} because they serve only
to assign rewards and conditioning to the critic during training. The deployed actor
selects actions from its observations alone, so the VLM remains completely
outside the real-time control loop, making it practical for learning fast and dynamic robotic motion. 

Figure~\ref{fig:method-overview} illustrates an overview of \name. In the
remainder of this section, we first detail how \name extracts semi-privileged
intermediate rewards and state attributes from completed rollouts
(Section~\ref{sec:rlcoach-training-signals}). We then describe how we pair
these signals with flow-native RL finetuning methods to directly improve a
pretrained generative policy (Section~\ref{sec:flow-native-rl}), followed by
our real-world training system for automated rewards, terminations, and
asynchronous resets (Section~\ref{sec:real-world-system}).

\begin{figure*}[!t]
  \centering
  \includegraphics[width=\textwidth]{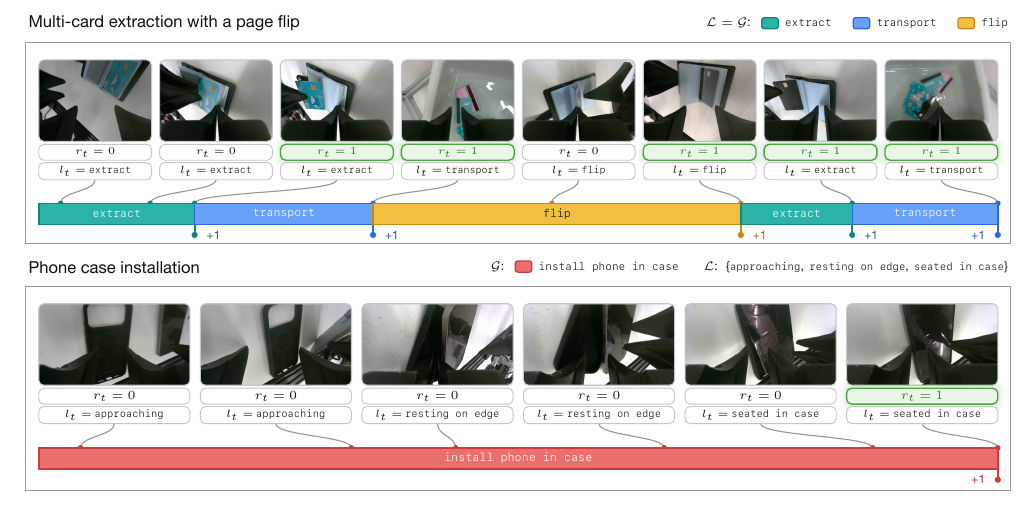}
  \caption{\textbf{Intermediate rewards ($r_t$) and state attributes ($l_t$) when $\mathcal{L} = \mathcal{G}$ vs.\ $\mathcal{L} \neq \mathcal{G}$.}
  \emph{Top (\textit{Take multiple credit cards out of a card holder}):} Multi-stage tasks decompose naturally into verifiable subtasks $\mathcal{G} = \{\text{extract}, \text{transport}, \text{flip}\}$, each yielding a binary $+1$ completion reward at the end of its segment; setting $\mathcal{L} = \mathcal{G}$ directly supplies the active execution phase to the critic at no extra specification cost.
  \emph{Bottom (\textit{Install a phone into a protective case}):} Contact-rich, single-stage tasks have only a single verifiable subtask ($\mathcal{G} = \{\text{install phone in case}\}$) with a terminal $+1$ reward, so reusing $\mathcal{G}$ would give the critic no intermediate state distinction. Decoupling $\mathcal{L} \neq \mathcal{G}$ into physical alignment states (\emph{approaching}, \emph{resting on edge}, \emph{seated in case}) exposes value-critical features to the critic without introducing hard-to-verify intermediate rewards.}
  \label{fig:wallets-rewards}
\end{figure*}

\subsection{Extracting Semi-Privileged Information using frontier VLMs}
\label{sec:rlcoach-training-signals}

Given a completed rollout $\tau = \{(o_t, a_t)\}_{t=1}^H$, \name runs a frontier
VLM offline to annotate each timestep $t$ with the following privileged information:

\paragraph{Binary subtask rewards ($r_t$)}
For each task $T$, we provide the VLM with a
set of semantic subtasks $\mathcal{G} = \{g_1, g_2, \dots, g_K\}$. Given a rollout, the
VLM first segments the episode into attempted subtasks, then independently
verifies each segment and assigns a binary reward $r_t = 1$ to its end frame if
the subtask succeeded, and $r_t = 0$ to all other frames (Algorithm~\ref{alg:rewards}). Figure~\ref{fig:method-overview} shows intermediate rewards for our \textit{Install a phone into a protective case} task. Figure~\ref{fig:wallets-rewards} provides another example, with our multi-step \textit{Take multiple credit cards out of a card holder} task. Note that we do not impose a fixed execution order over the subtasks $g_i \in \mathcal{G}$. Real-world manipulation tasks often admit multiple valid subtask sequences, and expressive, multimodal policies naturally exhibit mode switching between them, especially since the policies are often not themselves conditioned on the subtasks. Therefore, we let the
VLM identify the active subtask directly from the observed behavior rather than enforcing a predefined schedule. When the policy
switches to a new subtask while the current one remains incomplete, we treat
that end-frame as a regular non-terminal transition, allowing
temporal-difference (TD) updates to bootstrap directly across the switch. An
example of this assignment during a mode-switching episode is provided in
Appendix~\ref{app:long-episode}.

\paragraph{Text-based high-level state attributes ($l_t$)}
To predict future return, a critic must implicitly infer high-level features relevant to task progress from its observation input. When collecting real-world
samples is expensive, learning these features from raw pixels through noisy TD
targets alone is difficult. Denser rewards do not resolve this bottleneck on
their own, because the critic still needs to implicitly learn representations that are relevant to task progress with supervision coming from noisy target-Q values. To simplify critic learning,
we give the VLM a discrete set of possible state attributes
$\mathcal{L} = \{L_1, L_2, \dots, L_M\}$. The VLM assigns each observation $o_t$
an attribute $l_t \in \mathcal{L}$ (Algorithm~\ref{alg:features}). During training,
$l_t$ is appended solely to the critic input, yielding an asymmetric critic
$Q_\phi(o_t, a_t, l_t)$. This decreases the burden on the critic to learn representations from raw pixels, since the VLM supplies state attributes relevant to task progress. In this respect, \name mirrors asymmetric actor-critic in
simulation~\cite{asymmetric}, where access to ground-truth full-state
features substantially simplifies critic learning.

What should the state attributes in $\mathcal{L}$ encode to simplify critic learning? Ideally, elements of $\mathcal{L}$ should correspond to those features that the critic would otherwise have to learn via the temporal difference objective. It should expose task-relevant distinctions that strongly affect expected future return. An obvious choice for $\mathcal{L}$ in the case of a multi-stage task, then, is just the set of stages, or $\mathcal{G}$ as defined above! For tasks in our suite that are predominantly multi-stage, for instance \textit{Take a credit card out of a card holder}, we set $\mathcal{L} = \mathcal{G}$, reusing the subtask names to give the critic an explicit indicator of the active execution
phase without inferring it from pixels, at no additional specification cost. For tasks short-in-horizon but with contact-rich failure modes, we instead define $\mathcal{L}$ to capture
key alignment or contact distinctions. For example, for the \textit{Install a phone into a protective case} task,
whether the phone is properly aligned with the case or not determines if it is ready to be snapped into place. So, we define
$\mathcal{L} = \{\textit{approaching},\allowbreak\ \textit{resting on the case's edge},
\allowbreak\ \textit{seated in the case}\}$, as in Figure~\ref{fig:method-overview}. Arguably, such features can emerge in the latent representations of an ideal critic trained for this task. However, actually learning these representations from sparse reward supervision on small amounts of real-world data can be challenging~\cite{fujimoto2025towards}. Instead, we leverage the rich world understanding of a VLM to provide these attributes directly to the critic, making the learning problem much easier. Definitions of $\mathcal{L}$ and $\mathcal{G}$ for all our tasks can be found in Appendix~\ref{app:semantic-vocabularies}.

\begin{algorithm}[!htb]
  \caption{Intermediate Reward Assignment}
  \label{alg:rewards}
  \small
  \begin{algorithmic}[1]
    \Require Rollout observations $\{o_t\}_{t=1}^H$, task $T$, semantic subtasks
             $\mathcal{G} = \{g_1, \dots, g_K\}$, VLM $\mathcal{M}_{\text{VLM}}$
    \Ensure Intermediate binary rewards $\{r_t\}_{t=1}^H$
    \State Initialize $r_t \leftarrow 0$ for all $t \in \{1, \dots, H\}$
    \State $\mathcal{S} \leftarrow \mathcal{M}_{\text{VLM}}^{\text{segment}}\!
           \left(\{o_t\}_{t=1}^H,\, T,\, \mathcal{G}\right)$
           \Comment{Extract attempted segments $\{(g_k, t_k^{\text{start}}, t_k^{\text{end}})\}$}
    \ForAll{$(g_k, t_k^{\text{start}}, t_k^{\text{end}}) \in \mathcal{S}$}
      \State $O_k \leftarrow \{o_t\}_{t=t_k^{\text{start}}}^{t_k^{\text{end}}}$
             \Comment{Slice observations for subtask $g_k$}
      \State $y_k \leftarrow \mathcal{M}_{\text{VLM}}^{\text{verify}}\!
             \left(O_k,\, T,\, g_k\right) \in \{0, 1\}$
             \Comment{Independently verify subtask completion}
      \If{$y_k = 1$}
        \State $r_{t_k^{\text{end}}} \leftarrow 1$
               \Comment{Assign reward at segment end frame}
      \EndIf
    \EndFor
    \State \Return $\{r_t\}_{t=1}^H$
  \end{algorithmic}
\end{algorithm}

\begin{algorithm}[!htb]
  \caption{Critic Feature Assignment}
  \label{alg:features}
  \small
  \begin{algorithmic}[1]
    \Require Rollout observations $\{o_t\}_{t=1}^H$, task $T$, semantic
             categories $\mathcal{L} = \{L_1, \dots, L_M\}$, VLM $\mathcal{M}_{\text{VLM}}$
    \Ensure Critic features $\{l_t\}_{t=1}^H$
    \State $\{l_t\}_{t=1}^H \leftarrow \mathcal{M}_{\text{VLM}}^{\text{classify}}\!
           \left(\{o_t\}_{t=1}^H,\, T,\, \mathcal{L}\right)$
           \Comment{Assign $l_t \in \mathcal{L}$ to each observation $o_t$}
    \State \Return $\{l_t\}_{t=1}^H$
  \end{algorithmic}
\end{algorithm}

\subsection{Flow-Native RL Finetuning}
\label{sec:flow-native-rl}

Having established how \name trains a more accurate, \emph{semi-privileged} critic
$Q_\phi(o_t, a_t, l_t)$ via VLM privilege, the next question is how
to extract a performant policy from this critic in the real world. Our hypothesis is that an expressive parameterization of the actor would permit more efficient policy extraction from our critic. Many prior real-world RL stacks initialize from a pretrained generative policy $\pi_0(a_t \mid o_t)$ but keep
its weights frozen, instead learning additive action residuals~\cite{resfit},
edit policies~\cite{rlt}, or noise-space steering~\cite{dsrl}. While
freezing $\pi_0$ serves as a conservative safeguard when critics are noisy, it
can restrict how far the actor can depart from the base
distribution. To get the most
out of our \emph{semi-privileged} critic, we therefore directly finetune the weights
of the base flow policy $\pi_0(a_t \mid o_t)$. We refer to this as flow-native finetuning. To reduce the computational cost of finetuning a large generative model, we parameterize the update with Low-Rank
Adaptation \cite{lora}. As we show in
Section~\ref{sec:baseline-comparison}, direct flow-native finetuning
consistently outperforms residual, edit-based, and steering baselines.

Directly optimizing a multi-step flow policy against an off-policy critic
$Q_\phi(o_t, a_t, l_t)$ is challenging because naive backpropagation through
the full ODE integration chain is unstable and memory-intensive. We address
this by building on a recent flow-native finetuning algorithm---OGPO~\cite{ogpo}---for policy improvement across all real-world RL
runs (Algorithm~\ref{alg:training-loop}). At each state, OGPO draws multiple action samples from the flow policy,
evaluates them under the critic to construct a sampling-based advantage
estimate, and updates the policy with a PPO-style clipped objective without
differentiating through the sampling trajectory. 

To obtain tractable per-step log-probabilities along the denoising chain,
OGPO converts the flow model's deterministic ODE into a
marginal-preserving SDE via the stochastic interpolant correction of Albergo
et al.~\cite{Albergo2023StochasticIA}. While this ODE-to-SDE equivalence is
exact in the continuous-time limit, discretization error degrades the approximation under
low step counts (3--5) typical of flow manipulation policies.
Empirically, we find that executing SDE-sampled actions on physical hardware
produces overly jerky trajectories unsuitable for 20\,Hz real-world control. We
therefore decouple rollout execution from policy extraction: we collect
real-world trajectories via standard ODE integration, and invoke the SDE
formulation exclusively during policy extraction to sample denoising
trajectories and compute tractable log-probabilities as in OGPO. Although this
introduces a distribution mismatch for the critic, which is trained on
ODE-sampled rollout actions but evaluated on SDE-sampled actions during policy
extraction, we find empirically that this gap has negligible impact on RL.

We find that our framework is agnostic to the specific flow-native optimizer;
as shown in Appendix~\ref{app:qf3}, direct Q-gradient methods such as
QF3~\cite{qf3} can also achieve comparable sample efficiency to OGPO in our simulation
environments. We leave further exploration of these methods to future work.

\begin{algorithm}[!htb]
  \caption{Full \name Training Loop with Offline VLM Supervision}
  \label{alg:training-loop}
  \small
  \begin{algorithmic}[1]
    \Require Base flow policy $\pi_\theta$ (with LoRA), critic $Q_\phi$,
             target critic $\hat{Q}_\phi$, replay buffer $\mathcal{D}$,
             subtasks $\mathcal{G}$, state categories $\mathcal{L}$, VLM $\mathcal{M}_{\text{VLM}}$
    \Ensure Finetuned flow policy $\pi_\theta$
    \While{training budget remains}
      \State Collect rollouts with $\pi_\theta(\cdot \mid o_t)$
             \Comment{1. Online collection}
      \ForAll{rollout $\{(o_t, a_t)\}_{t=0}^{T}$}
             \Comment{2. Offline VLM annotation}
        \State Annotate $\{r_t\}$ using $\mathcal{M}_{\text{VLM}}, \mathcal{G}$
               \Comment{Alg.~\ref{alg:rewards}}
        \State Annotate $\{l_t\}$ using $\mathcal{M}_{\text{VLM}}, \mathcal{L}$
               \Comment{Alg.~\ref{alg:features}}
        \State Add $\{(o_t, a_t, r_t, l_t)\}_{t=0}^{T}$ to $\mathcal{D}$
      \EndFor
      \For{critic update steps}
             \Comment{3. Asymmetric critic update}
        \State Sample $(o_t, a_t, r_t, l_t, o_{t+1}, l_{t+1}) \sim \mathcal{D}$,\ $a_{t+1} \sim \pi_\theta(\cdot \mid o_{t+1})$
        \State Update $Q_\phi(o_t, a_t, l_t)$ toward $r_t + \gamma \hat{Q}_\phi(o_{t+1}, a_{t+1}, l_{t+1})$
        \State Soft-update target critic $\hat{Q}_\phi$ toward $Q_\phi$
      \EndFor
      \For{policy update steps}
             \Comment{4. Flow-native actor update}
        \State Sample $(o_t, l_t) \sim \mathcal{D}$
        \State Update $\pi_\theta$ via OGPO / QF3 using $\hat{Q}_\phi(o_t, \cdot, l_t)$
               \Comment{Actor sees only $o_t$}
      \EndFor
    \EndWhile
    \State \Return $\pi_\theta$
  \end{algorithmic}
\end{algorithm}

\subsection{Rewards, Terminations, and Resets in the Real World}
\label{sec:real-world-system}

Running off-policy RL in the real world requires handling reward assignment,
episode termination, and environment resets without bottlenecking data
collection. As described in Section~\ref{sec:rlcoach-training-signals}, all
rewards are annotated offline by the VLM over the full completed episode. To further reduce human effort, we also automate episode termination by
running a VLM monitor asynchronously alongside the deployed policy during
rollout execution, halting the robot whenever it enters an irrecoverable state. Together, automated offline reward labeling and online failure termination
eliminate the need for continuous human oversight during rollouts, reducing
human effort in data collection solely to resets between episodes when indicated by the VLM monitor.

\section{Experiments and Results}
\label{sec:experiments}

Our experiments are designed to evaluate our approach against existing real-world RL methods and to isolate how each component of our system contributes to performance. Specifically, we aim to answer four key questions:

\noindent\textbf{(a)} How does real-world RL with \name perform on our real-world evaluation tasks?

\noindent\textbf{(b)} Within our privileged signals, how do intermediate rewards and text-based high-level state attributes affect learning?

\noindent\textbf{(c)} How does flow-native finetuning compare to existing RWRL finetuning approaches, and what behavioral differences emerge in the resulting policy compared to popular residual and edit-based methods?

\noindent\textbf{(d)} How does our approach to real-world RL alter policy behavior on physical hardware? In particular, are throughput gains driven by higher joint velocities or more efficient manipulation trajectories?

\subsection*{Setup}

\textbf{Tasks.}
To answer these questions, we evaluate across a suite of 10 manipulation tasks:
7 in the real world and 3 in simulation. Our real-world tasks are performed on a
bimanual I2RT-YAM robot and span varying degrees of contact-rich dynamics and
multi-step horizons:
(1)~\textit{Load dishes into a dishrack},
(2)~\textit{Take a credit card out of a card holder},
(3)~\textit{Install a phone into a protective case},
(4)~\textit{Unscrew a bottle cap},
(5)~\textit{Take multiple credit cards out of a card holder} (with a page flip between cards),
(6)~\textit{Clean up empty bottles from a table into a bin}, and
(7)~\textit{Place snacks into a paper bag}.
In simulation, we evaluate on 3 tasks from ABC-Sim~\cite{abc}: \textit{Throw Plastic
Bottles into Bin} (\textit{Throw bottles}), \textit{Load Dishes in Dishrack} (\textit{Load dishes}), and \textit{Handoff}.
Details about the task and reward specification of the tasks can be found in Appendix~\ref{app:task-rewards}.

\textbf{Base policy, VLM, and inference details.}
A base policy for RL should be one that has some basic capabilities in reasonably diverse scenarios. In our experiments, we use the open-source ABC-VLA~\cite{abc} checkpoint as our base policy for RL. \name does not depend on the base policy's details, and we expect it to be applicable with other base policies as well.
For \textit{Take a credit card out of a card holder}, \textit{Take multiple credit
cards out of a card holder}, and \textit{Install a phone into a protective
case}, we first finetune this checkpoint with behavior cloning on single-task data from ABC-130K~\cite{abc} to obtain a stronger base
policy. More details of the base model and the finetuning can be found in Appendix~\ref{app:base-finetuning}. To produce smooth real-world rollouts, we use real-time chunking~\cite{rtc} during
inference. RTC appends a delayed action history to the observation space; we
account for this augmented observation during RL training. We use GPT-6 Astra~\cite{astra} as the frontier VLM in our experiments.

\noindent\textbf{Critic architecture.}
To build the visual representation for the critic $Q_\phi(o_t, a_t, l_t)$, we
apply attention pooling over the image tokens produced by the actor's VLM
backbone, CLIP~\cite{clip}, and DINOv3~\cite{dinov3}, yielding a 256-dimensional embedding per camera.
These visual embeddings are concatenated with the robot joint state vector, the
action chunk $a_t$, and the pooled adaLN conditioning vector from the adaLN~\cite{Peebles2022ScalableDM, Perez2017FiLMVR}
diffusion head. To condition on the semi-privileged state attribute
$l_t \in \mathcal{L}$, we map each category to a task-specific learnable
embedding and concatenate it with this feature vector. The combined
representation is passed through a three-layer MLP with hidden dimension 512,
which predicts a categorical value distribution over bins spanning 0 and maximum possible return~\cite{bellemare2017distributional}.

\noindent Hyperparameters for our RL runs for each task can be found in Appendix~\ref{app:hyperparameters}.

\subsection{Real-World Performance on Evaluation Tasks}
\label{sec:real-world-results}

\begin{figure*}[!t]
  \centering
  \includegraphics[width=.94\textwidth]{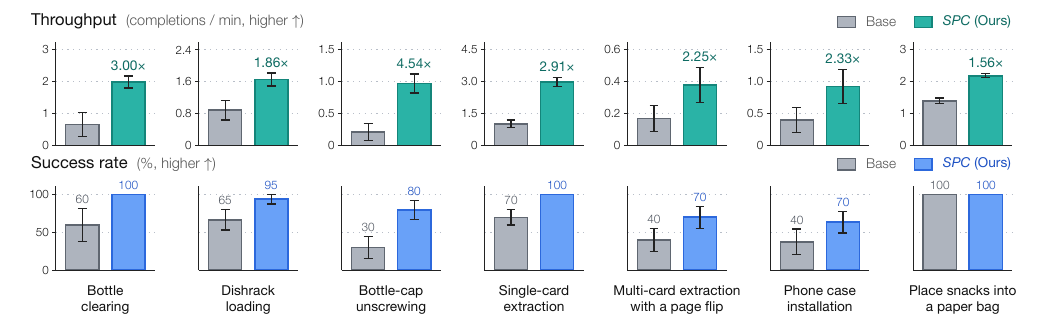}
  \caption{\textbf{Real-world policy performance.}
  Throughput (top) and success rate (bottom) for the
  base and \textit{\name}-trained policies across seven real-world evaluation
  cohorts. \name improves success rate and throughput of our policy across our real-world tasks. A completion is defined as successfully completing the full task.}
  \label{fig:real-results}
\end{figure*}

To answer question~(a), Figure~\ref{fig:real-results} compares the base and trained policies across our
real-world tasks. We report success
rate (SR) and throughput (completions per minute). Our evaluations are done using A/B testing over 20 rollouts. We also control for the initial state within each A/B pair to further improve the reliability of our evaluation.

The trained policy achieves higher observed throughput across all our tasks. Success rates also increase for all our tasks except \textit{Place snacks into a paper bag}, where the base policy is already proficient in task completion, so we only see improvement in speed. This shows that \name's rewards provide a good proxy to real world performance metrics.

\subsection{How Do \textit{SPC}'s Signals Help Training?}
\label{sec:PPC-signals}

To answer question~(b), we test if \textit{SPC}'s signals enable more
sample-efficient policy improvement in the real world compared to doing real-world RL without them. We test \name's subtask rewards and state attributes in separate ablations.

\medskip
\noindent\begin{minipage}[c]{.48\textwidth}
\noindent{\textbf{Subtask rewards}} Figure~\ref{fig:subtask-reward-ablation} compares training with \name's subtask rewards against training with a sparse, terminal-only binary reward on \textit{Take a credit card out of a card holder}. We find that training with a terminal-only reward fails to improve over the base policy and degrades success rate, whereas subtask rewards drive substantial gains in both throughput and success rate. Without intermediate rewards, the critic struggles with credit assignment across long horizons, and noisy gradients degrade the base policy over the course of RL.
\end{minipage}\hfill
\begin{minipage}[c]{.49\textwidth}
  \centering
  \captionsetup{font=small,labelfont=bf,skip=5pt}
  \includegraphics[width=\linewidth]{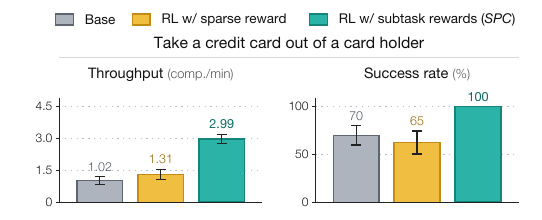}
  \captionof{figure}{\textbf{Comparing subtask rewards on single-card extraction.}
  Throughput (left) and success rate (right) for base, sparse terminal-only RL, and \textit{SPC}.}
  \label{fig:subtask-reward-ablation}
\end{minipage}
\medskip

\begin{figure*}[!t]
  \centering
  \begin{minipage}[b]{.455\textwidth}
    \centering
    \includegraphics[width=\linewidth]{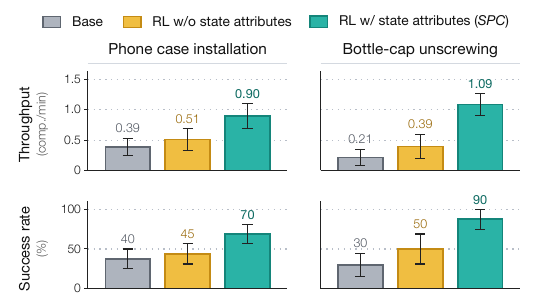}\\[2pt]
    {\small\textbf{(a)} Real-world critic state-attribute ablation}
  \end{minipage}\hspace{.04\textwidth}%
  \begin{minipage}[b]{.415\textwidth}
    \centering
    \includegraphics[width=\linewidth]{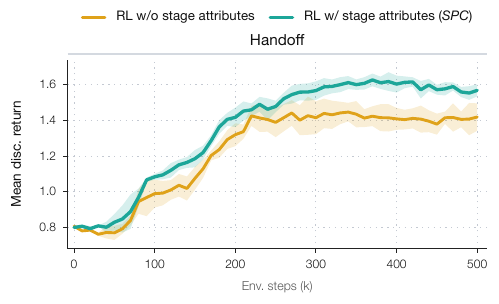}\\[2pt]
    {\small\textbf{(b)} Simulated \textit{Handoff} stage-conditioning ($\mathcal{L}=\mathcal{G}$)}
  \end{minipage}
  \captionsetup{skip=4pt}
  \caption{\textbf{Ablation of high-level state attributes as critic input.}
  \textbf{(a)}~Throughput (top) and success rate (bottom) on phone case installation and
  bottle-cap unscrewing comparing the base policy, RL without state
  attributes, and full \textit{\name} with state attributes (both RL settings use the same \textit{SPC} subtask rewards). \name's critic inputs enable policy improvement.
  \textbf{(b)}~Mean discounted return across environment steps on simulated \textit{Handoff} ($\mathcal{L} = \mathcal{G}$) with and without stage attributes supplied to the critic.}
  \label{fig:critic-input-ablation}
  \vspace{-6pt}
\end{figure*}

\begin{figure*}[!htb]
  \centering
  \includegraphics[width=\textwidth]{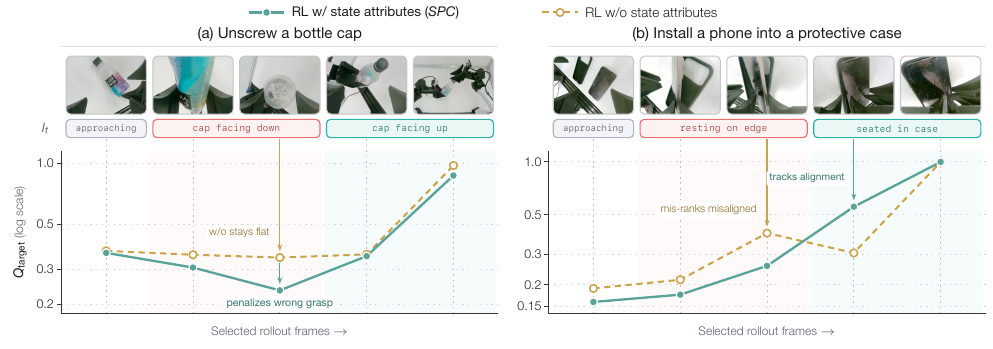}
  \caption{\textbf{Qualitative critic value analysis with and without semi-privileged state attributes ($l_t$).}
  Target-critic mean $Q_{\text{target}}$ evaluated on observations from an episode of \textbf{(a)}~\textit{Unscrew a bottle cap} and \textbf{(b)}~\textit{Install a phone into a protective case}. With state attributes supplied to the critic (\textit{SPC}, teal), predicted Q-values drop when the bottle is grasped with the cap facing down and track progress monotonically as the phone aligns and seats in the case, whereas the unconditioned critic (amber) remains flat or mis-ranks misaligned states.}
  \label{fig:critic-analysis}
\end{figure*}

\noindent{\textbf{Conditioning the critic on state attributes.}} Figure~\ref{fig:critic-input-ablation}a compares policies trained with and without \name's state attributes supplied to the critic. In both conditions, the reward function is fixed for each task. Providing state attributes to the critic improves performance on both \textit{Install a phone into a protective case} and \textit{Unscrew a bottle cap}. These state attributes simplify value estimation and reduce noise in TD bootstrapping. In Figure~\ref{fig:critic-analysis}, we qualitatively analyze the critic's value predictions along rollouts when trained with versus without semi-privileged state attributes ($l_t$). Conditioning on $l_t$ enables the critic to track physical task progress more faithfully. On \textit{Unscrew a bottle cap}, for instance, \name's predicted expected return drops when the robot grasps the bottle in the wrong orientation---appropriately reflecting that success is pushed further into the future, since the bottle must be regrasped before it can be unscrewed. Similarly, on \textit{Install a phone into a protective case}, the conditioned critic's Q-values more accurately track intermediate progress as the robot pushes the phone into alignment with the case.

To isolate the effect of critic conditioning in the $\mathcal{L} = \mathcal{G}$
regime, we evaluate it on the simulated \textit{Handoff} task, where $l_t$
directly encodes the active subtask stage.
Figure~\ref{fig:critic-input-ablation}b compares RL with and without conditioning
the critic on these VLM-extracted stage attributes. We find that the
stage-conditioned critic achieves a higher performance ceiling than its
unconditioned counterpart.

\FloatBarrier
\vspace{-4pt}
\subsection{Flow-Native Finetuning vs.\ Existing Methods}
\label{sec:baseline-comparison}

To answer question~(c), we compare our flow-native RL finetuning approach
(with LoRA) against 3 representative baselines:
\vspace{-4pt}
\begin{enumerate}\setlength{\itemsep}{0pt}\setlength{\parskip}{0pt}\setlength{\parsep}{0pt}
  \item \textbf{Additive residuals:} Representative of methods such as
  ResFiT~\cite{resfit},
  Residual Policy Learning (Silver et al.)~\cite{residual},
  and Policy Decorator~\cite{decorator}. A small network
  takes observations as input and predicts action deltas that are added directly
  to the frozen base policy's actions.
  \item \textbf{Edit-based residuals:} Representative of edit-based approaches
  such as RLT~\cite{rlt}. A small network takes both
  observations and the frozen base policy's proposed actions as input and predicts
  refined actions.
  \item \textbf{Steering-based:} Representative of latent noise-steering approaches such as DSRL~\cite{dsrl}, which learns to select appropriate initial noise vectors to steer the base
  model's denoising process.
\end{enumerate}
\vspace{-4pt}

We conduct this comparison on three simulation tasks: \textit{Throw bottles}, \textit{Load dishes}, and \textit{Handoff}
(Figure~\ref{fig:baselines}).

We find that flow-native RL outperforms these baselines in both
sample efficiency and final performance. By optimizing the generative policy
directly, flow-native RL leverages the full expressiveness of the base policy,
enabling both more effective exploration and traversal of a richer policy space.

\vspace{2pt}
\noindent\begin{minipage}{\textwidth}
  \centering
  \captionsetup{skip=3pt}
  \includegraphics[width=.86\textwidth]{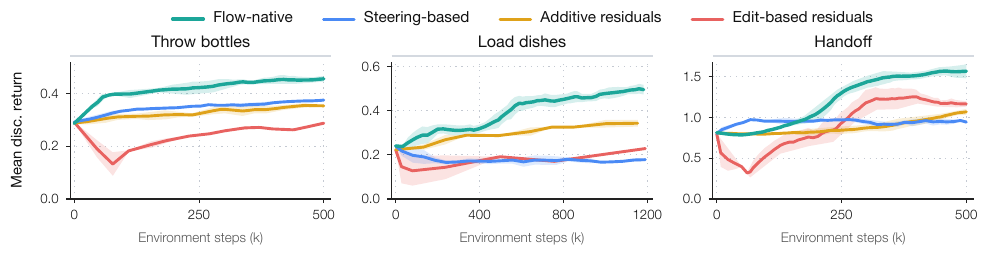}
  \captionof{figure}{\textbf{Comparing flow-native RL with baselines.}
  Comparing Flow-native, Steering-based, Additive residuals, and Edit-based residuals across three simulation environments (\textit{Throw bottles}, \textit{Load dishes}, and \textit{Handoff}).}
  \label{fig:baselines}
\end{minipage}

\medskip
\noindent\begin{minipage}[c]{.53\textwidth}
We also observe a clear qualitative and quantitative difference
in execution smoothness of policies resulting from these approaches: additive and edit-based residual methods produce
noticeably jerkier trajectories than flow-native finetuning at similar task
performance. Figure~\ref{fig:smoothness}
quantifies this difference for the TD3 residual~\cite{td3} using joint commands on the \textit{Clean up empty bottles from a table into a bin} task in the real world. We hypothesize that this
arises because residual heads implicitly model exploration as an independent
Gaussian perturbation on top of base actions. This injects non-smooth actions into the collected data and the learned policy. In contrast, the
iterative denoising process in flow-native finetuning acts as a strong temporal
inductive bias which naturally preserves smooth trajectories.
\end{minipage}\hfill
\begin{minipage}[c]{.44\textwidth}
  \centering
  \captionsetup{font=small,labelfont=bf,skip=5pt}
  \includegraphics[width=\linewidth]{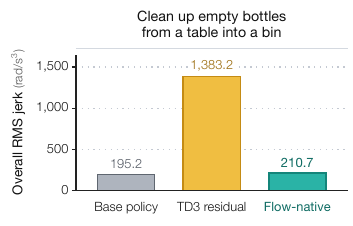}
  \captionof{figure}{\textbf{Flow-native finetuning stays close to the base policy in overall RMS command jerk.} TD3 residual RL has $6.6\times$ the overall RMS command jerk of flow-native finetuning.}
  \label{fig:smoothness}
\end{minipage}
\medskip

\begin{figure*}[!t]
  \centering
  \includegraphics[width=.98\textwidth]{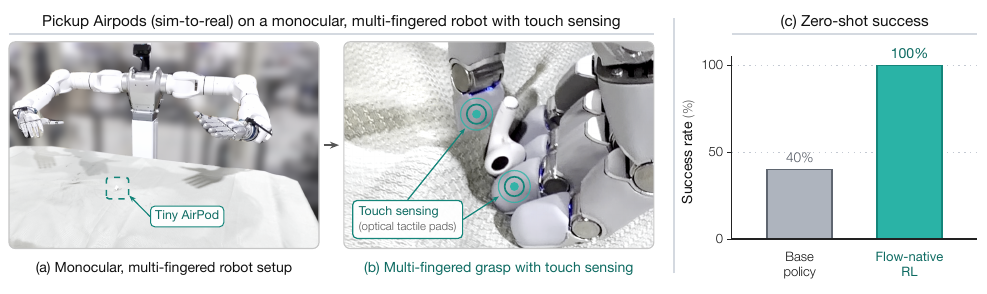}
  \caption{\textbf{Zero-shot \textit{Pickup Airpods (sim-to-real)} on a monocular, multi-fingered robot with touch sensing.}
  Left: (a)~monocular, multi-fingered robot setup with the tiny AirPod target and (b)~close-up of a multi-fingered grasp using fingertip touch sensing during real-world rollout, trained with \name in a high-fidelity simulator.
  Right: (c)~zero-shot real hardware pickup success rises from 40\% with the base policy to 100\% after flow-native RL finetuning.}
  \label{fig:sharpa}
\end{figure*}

To further stress-test flow-native finetuning in a high-DoF, precision-critical
regime, we apply it to a diffusion policy controlling a monocular,
multi-fingered robot with touch sensing tasked with picking up very small
objects (\textit{Pickup Airpods (sim-to-real)}) in a high-fidelity simulator.
Flow-native finetuning reliably improves policy performance even under these
fine-grained, high-dimensional contact dynamics. Moreover, the RL-finetuned
policy transfers zero-shot to the real world: on the physical robot, AirPod
pickup success rises from 40\% with the base policy to 100\% with the
RL-finetuned policy (Figure~\ref{fig:sharpa}).

\FloatBarrier
\subsection{Behavioral Analysis on Physical Hardware}
\label{sec:behavioral-analysis}

Finally, to answer how real-world RL alters policy behavior, we decompose the mechanism behind \name's
throughput gains into two complementary kinematic quantities: \emph{execution
speed}, measured by mean joint speed, and \emph{spatial efficiency}, measured by total
end-effector path length over successful episodes. Mean joint speed directly
captures how fast the robot moves its actuators at each control step,
quantifying raw execution tempo. Total end-effector path length is cumulative Cartesian distance traveled by the grippers to complete the
task. It isolates strategic efficiency independently of speed. Simply replaying
the teleoperated trajectory faster leaves total path length unchanged, whereas
reducing path length requires changing the underlying motion plan to eliminate
hesitation, redundant adjustments, and circuitous paths. Across both \textit{Load dishes into a dishrack} and \textit{Take a credit card out of a card holder} (Figure~\ref{fig:motion-efficiency}), \name
simultaneously increases mean joint speed and decreases total end-effector path
length. These results indicate that \name's throughput gains stem not merely
from executing the teleoperated strategy faster, but from discovering shorter,
more direct trajectories alongside faster physical execution.

\medskip
\noindent\begin{minipage}{\textwidth}
  \centering
  \captionsetup{font={normalsize},labelfont={bf}}
  \includegraphics[width=.84\textwidth]{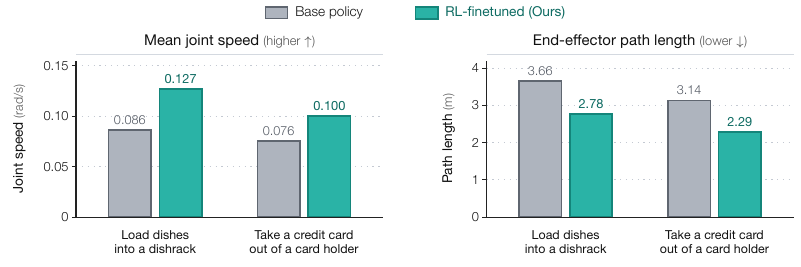}
  \captionof{figure}{\textbf{Faster joints and shorter paths on \textit{Load dishes into a dishrack} and \textit{Take a credit card out of a card holder}.}
  Mean absolute joint velocity and total end-effector path
  length for the base and RL-finetuned policies.}
  \label{fig:motion-efficiency}
\end{minipage}

\section{Related Work}

\subsection{Real-World Reinforcement Learning}

Early real-world robot RL achieved physical sample efficiency by constraining
the policy class or learning explicit forward dynamics models. In policy
search, methods over parameterized motor primitives~\cite{rwr, power, reps}
acquired physical skills
in tens of rollouts, though they relied on low-dimensional state representations
rather than raw pixels. In parallel, model-based real-world RL pursued sample
efficiency by planning or optimizing inside learned dynamics models~\cite{pilco, visual-foresight, pddm, daydreamer}. While effective on shorter-horizon or localized
skills, learned dynamics models struggle with compounding prediction errors over
long horizons and discontinuous contacts. \citet{gps} iteratively optimized local time-varying linear-Gaussian
controllers via LQR and distilled them into visuomotor CNNs. Subsequent
advances in model-free off-policy deep RL removed this reliance on local
trajectory optimization: \citet{qtopt} trained a vision-based Q-function across
a fleet of robots and used the Cross-Entropy Method (CEM) for action extraction
to achieve robust real-world grasping. More recently, practical single-robot
frameworks such as SERL~\cite{serl} and HIL-SERL~\cite{hilserl} combined
demo-bootstrapped off-policy RL with active human-in-the-loop interventions to
train compact policies directly on hardware, though they remain primarily
focused on shorter-horizon manipulation tasks. While recent systems have begun
deploying RL post-training of pretrained policies on real
robots~\cite{resfit, dsrl, rlt, pld, lei2025rl}, scaling autonomous real-world RL to
long-horizon, contact-rich manipulation without continuous human intervention
remains bottlenecked by credit assignment and value estimation. This is the gap \name addresses via VLM supervision.

\subsection{Off-Policy RL Algorithms and Generative Policy Finetuning}

Sample-efficient policy improvement from prior datasets builds on a long line
of offline-to-online RL algorithms. Extending Reward-Weighted Regression (RWR)~\cite{rwr} to deep architectures, \citet{awr} and
\citet{awac} use advantage-weighted policy updates to keep actor updates close
to the behavior distribution while rapidly finetuning online from offline
demonstrations. \citet{rlpd} further stabilized demo-bootstrapped off-policy RL
by combining symmetric offline--online batch sampling with critic ensembles. 

As expressive diffusion and flow-matching models have become standard robot
policies, algorithmic work has shifted toward post-training pretrained
generative actors with RL rather than training compact policies from scratch.
A dominant class of methods keeps the base policy frozen and trains lightweight
wrappers to modify its behavior: additive per-step action
residuals~\cite{resfit}, compact actor-critic heads over readout tokens or
action edits~\cite{rlt, expo-ft}, latent noise-space steering~\cite{dsrl}, or
residual probing distilled back into the base policy via supervised
finetuning~\cite{pld}. While freezing the base policy provides a conservative
safeguard when critics are noisy, restricting updates to additive corrections,
edits, or latent steering limits policy expressiveness on contact-rich,
multi-modal tasks. More recent flow-native algorithms update generative policy
weights directly without unstable backpropagation through the full sampling
chain, using either sampling-based PPO-style advantage updates over denoising
trajectories~\cite{ogpo} or Q-gradients~\cite{qf3, lei2025rl, shi2026flowdpg, fql, rql, yang2023policy, zhang2026reinflow, li2026q}. We show that
expressive flow-native finetuning substantially outperforms residual,
edit-based, and steering approaches.

\name also connects to the line of work introduced by asymmetric
actor-critic~\cite{asymmetric}, where the critic receives privileged
ground-truth simulator state during training. In real-world robotics, SPARR~\cite{sparr} similarly
leverages observation asymmetry by pairing a simulation-trained state-based
base policy with a vision-conditioned real-world residual policy. Counterfactual Credit
Assignment~\cite{cca} conditions value baselines on trajectory-level hindsight
information to reduce variance in credit assignment, and Le Critique~\cite{lecritique} extends privileged
value functions to LLM RL by conditioning critics on training-time-only context. \name brings this paradigm to
purely real-world visuomotor RL without a simulator or oracle state: by using
an off-the-shelf frontier VLM offline in hindsight to supply discrete state
attributes ($l_t$) exclusively to the critic. VaDaR~\cite{vadar} leverages training-time subgoal completions to train a disaggregated per-subgoal critic and extract a subgoal-agnostic policy via completion-weighted value aggregation.

\subsection{Automating Rewards for Real-World RL}

Manually specifying rewards or annotating outcomes is a longstanding bottleneck
for real-world RL. In simulation, LLM-based code-generation
frameworks~\cite{text2reward, eureka} synthesize dense executable reward
functions directly from language instructions, but they rely on programmatic
access to simulator state that is unavailable on physical robots. To extract
visual rewards from raw pixels, representation-based methods~\cite{liv, vip}
pretrain goal- and language-conditioned value embeddings on human videos, while
\citet{successvqa} and \citet{rl-vlm-f} query pretrained VLMs for binary
success classification or pairwise visual preferences. More recent zero-shot
approaches elicit dense task-progress estimates directly from off-the-shelf
video VLMs---by posing progress prediction as temporal ordering over shuffled
frames~\cite{gvl}, probing internal completion-token
probabilities~\cite{topreward}, or decoupling objective scene description from scoring to curb confirmation bias~\cite{dna}.

A parallel line of work post-trains specialized robotic vision-language reward
and process reward models (PRMs) on large-scale manipulation corpora to produce
calibrated progress signals. These include language-conditioned progress models
for cross-task adaptation~\cite{rewind}, stage-aware dense reward models for
long-horizon manipulation~\cite{sarm, sarm2}, unified
vision-language-action-critic models~\cite{vlac}, multi-view and history-aware
PRMs paired with policy-invariant shaping~\cite{robodopamine, robodopamine2},
general-purpose VLM reward models trained with counterfactual negative and
temporal-clipping augmentations~\cite{roboreward}, and dual-objective models
combining intra-trajectory progress with inter-trajectory
comparisons~\cite{robometer}. \name's reward
design is substantially simpler: querying an off-the-shelf frontier VLM offline
in hindsight solely for verifiable binary subtask rewards ($r_t$) requires no
domain-specific reward-model training and introduces far less bias into the
underlying RL objective than dense progress shaping.

\section{Limitations and Future Work}
\name's primary limitation is the reliance on a user to manually specify the subtask
set $\mathcal{G}$ and state attributes $\mathcal{L}$ for each task. Methods
that automatically infer subtasks and state attributes in free-form language
would make the RL loop substantially more autonomous and scalable. Furthermore,
truly scaling real-world RL requires joint multi-task training. Whereas
single-task RL currently requires non-zero initial performance from the base
policy to bootstrap improvement, training jointly across tasks could allow
learning signals from one task to transfer to others, progressively expanding
the policy's capabilities and potentially enabling improvement even on tasks
where the base policy initially achieves zero success. We leave these avenues
as promising directions for future work.

\section{Conclusion}
We introduced RL with Semi-Privileged Critics (\name), a framework for scaling
off-policy reinforcement learning to long-horizon, contact-rich manipulation in
the real world. By using a frontier VLM offline in hindsight to supply both
verifiable binary subtask rewards and text-based high-level state attributes
exclusively to the critic, \name mitigates the coupled bottlenecks of
long-horizon credit assignment and value estimation from raw pixels without
placing the VLM in the real-time control loop. Paired with flow-native RL
finetuning, \name improves success rates and increases execution throughput by
2.64x on average across seven real-world tasks.

\subsection*{Acknowledgments}

Himanshu was funded by Komatsu Research, the DARPA Transfer from
Imprecise and Abstract Models to Autonomous Technologies (TIAMAT) program, and internship at Amazon, FAR. We thank Lambda for sponsoring a part of the compute for this project. We would like to thank Ashish Kumar, Antonio Loquercio, Gurusha Juneja, Arthur Allshire, Chung Min Kim, Hongsuk Choi, David McAllister, Jesse Zhang, Mateo Guaman Castro, Rutav Shah, Harman Singh, Anusha Nagabandi, Max Simchowitz, Marius Memmel, Kenny Shaw and Rishabh Tiwari for discussions along the way. We would like to thank Akash Sharma and Shivansh Soni for helping in evaluations and recording videos. 

\clearpage 

\begingroup
  \hypersetup{urlcolor=black}%
  \bibliographystyle{plainnat}
  \bibliography{references}

\begin{thebibliography}{67}
\providecommand{\natexlab}[1]{#1}
\providecommand{\url}[1]{\texttt{#1}}
\expandafter\ifx\csname urlstyle\endcsname\relax
  \providecommand{\doi}[1]{doi: #1}\else
  \providecommand{\doi}{doi: \begingroup \urlstyle{rm}\Url}\fi

\bibitem[Albergo et~al.(2025)Albergo, Boffi, and
  Vanden-Eijnden]{Albergo2023StochasticIA}
Michael~Samuel Albergo, Nicholas~Matthew Boffi, and Eric Vanden-Eijnden.
\newblock Stochastic interpolants: A unifying framework for flows and
  diffusions.
\newblock \emph{J. Mach. Learn. Res.}, 26:\penalty0 209:1--209:80, 2025.

\bibitem[Allshire et~al.(2026)Allshire, Singh, Singh, Rashid, Choi, McAllister,
  Yu, Chen, Huang, Abbeel, Chen, Duan, Isola, Malik, Shentu, Shi, Wu, and
  Kanazawa]{abc}
Arthur Allshire, Himanshu~Gaurav Singh, Ritvik Singh, Adam Rashid, Hongsuk
  Choi, David McAllister, Justin Yu, Yiyuan Chen, Huang Huang, Pieter Abbeel,
  Xi~Chen, Rocky Duan, Phillip Isola, Jitendra Malik, Fred Shentu, Guanya Shi,
  Philipp Wu, and Angjoo Kanazawa.
\newblock \href{https://arxiv.org/abs/2606.27375}{Scalable Behavior Cloning
  with Open Data, Training, and Evaluation}.
\newblock \emph{arXiv preprint arXiv:2606.27375}, 2026.

\bibitem[Ankile et~al.(2025)Ankile, Jiang, Duan, Shi, Abbeel, and
  Nagabandi]{resfit}
Lars Ankile, Zhenyu Jiang, Rocky Duan, Guanya Shi, Pieter Abbeel, and Anusha
  Nagabandi.
\newblock \href{https://arxiv.org/abs/2509.19301}{Residual Off-Policy {RL} for
  Finetuning Behavior Cloning Policies}.
\newblock \emph{arXiv preprint arXiv:2509.19301}, 2025.

\bibitem[Ball et~al.(2023)Ball, Smith, Kostrikov, and Levine]{rlpd}
Philip~J. Ball, Laura Smith, Ilya Kostrikov, and Sergey Levine.
\newblock \href{https://proceedings.mlr.press/v202/ball23a.html}{Efficient
  Online Reinforcement Learning with Offline Data}.
\newblock In \emph{Proceedings of the 40th International Conference on Machine
  Learning}, volume 202, pages 1577--1594, 2023.

\bibitem[Bellemare et~al.(2017)Bellemare, Dabney, and
  Munos]{bellemare2017distributional}
Marc~G. Bellemare, Will Dabney, and R{\'e}mi Munos.
\newblock A distributional perspective on reinforcement learning.
\newblock In \emph{International Conference on Machine Learning}, pages
  449--458. PMLR, 2017.

\bibitem[Black et~al.(2025)Black, Galliker, and Levine]{rtc}
Kevin Black, Manuel~Y. Galliker, and Sergey Levine.
\newblock \href{https://arxiv.org/abs/2506.07339}{Real-Time Execution of Action
  Chunking Flow Policies}.
\newblock In \emph{Advances in Neural Information Processing Systems}, 2025.

\bibitem[Chen et~al.(2025)Chen, Yu, Schwager, Abbeel, Shentu, and Wu]{sarm}
Qianzhong Chen, Justin Yu, Mac Schwager, Pieter Abbeel, Yide Shentu, and
  Philipp Wu.
\newblock \href{https://arxiv.org/abs/2509.25358}{{SARM}: Stage-Aware Reward
  Modeling for Long Horizon Robot Manipulation}.
\newblock \emph{arXiv preprint arXiv:2509.25358}, 2025.

\bibitem[Chen et~al.(2026{\natexlab{a}})Chen, Zheng, Yu, Huang, Sun, Goldberg,
  Wen, Abbeel, Shentu, Wu, and Schwager]{sarm2}
Qianzhong Chen, Hau Zheng, Justin Yu, Suning Huang, Jiankai Sun, Ken Goldberg,
  Chuan Wen, Pieter Abbeel, Yide Shentu, Philipp Wu, and Mac Schwager.
\newblock \href{https://arxiv.org/abs/2606.10305}{{SARM2}: Multi-Task
  Stage-Aware Reward Modeling for Self-Improving Robotic Manipulation}.
\newblock \emph{arXiv preprint arXiv:2606.10305}, 2026{\natexlab{a}}.

\bibitem[Chen et~al.(2026{\natexlab{b}})Chen, Harrison, Lee, Yang, Ren,
  Ratliff, Duan, Fox, and Krishna]{topreward}
Shirui Chen, Cole Harrison, Ying-Chun Lee, Angela~Jin Yang, Zhongzheng Ren,
  Lillian~J. Ratliff, Jiafei Duan, Dieter Fox, and Ranjay Krishna.
\newblock \href{https://arxiv.org/abs/2602.19313}{{TOPReward}: Token
  Probabilities as Hidden Zero-Shot Rewards for Robotics}.
\newblock \emph{arXiv preprint arXiv:2602.19313}, 2026{\natexlab{b}}.

\bibitem[Deisenroth and Rasmussen(2011)]{pilco}
Marc~Peter Deisenroth and Carl~Edward Rasmussen.
\newblock \href{https://icml.cc/2011/papers/323_icmlpaper.pdf}{{PILCO}: A
  Model-Based and Data-Efficient Approach to Policy Search}.
\newblock In \emph{Proceedings of the 28th International Conference on Machine
  Learning (ICML)}, pages 465--472, 2011.

\bibitem[Dong et~al.(2026)Dong, Hung, Gao, Sadigh, and Finn]{expo-ft}
Perry Dong, Kuo-Han Hung, Tian Gao, Dorsa Sadigh, and Chelsea Finn.
\newblock {EXPO-FT}: Sample-efficient reinforcement learning finetuning for
  vision-language-action models.
\newblock \emph{arXiv preprint arXiv:2605.25477}, 2026.
\newblock URL \url{https://arxiv.org/abs/2605.25477}.

\bibitem[Du et~al.(2023)Du, Konyushkova, Denil, Raju, Landon, Hill, de~Freitas,
  and Cabi]{successvqa}
Yuqing Du, Ksenia Konyushkova, Misha Denil, Akhil Raju, Jessica Landon, Felix
  Hill, Nando de~Freitas, and Serkan Cabi.
\newblock \href{https://arxiv.org/abs/2303.07280}{Vision-Language Models as
  Success Detectors}.
\newblock In \emph{Conference on Lifelong Learning Agents (CoLLAs)}, 2023.

\bibitem[Ebert et~al.(2018)Ebert, Finn, Dasari, Xie, Lee, and
  Levine]{visual-foresight}
Frederik Ebert, Chelsea Finn, Sudeep Dasari, Annie Xie, Alex Lee, and Sergey
  Levine.
\newblock \href{https://arxiv.org/abs/1812.00568}{Visual Foresight: Model-Based
  Deep Reinforcement Learning for Vision-Based Robotic Control}.
\newblock \emph{arXiv preprint arXiv:1812.00568}, 2018.

\bibitem[Fujimoto et~al.(2018)Fujimoto, van Hoof, and Meger]{td3}
Scott Fujimoto, Herke van Hoof, and David Meger.
\newblock Addressing function approximation error in actor-critic methods.
\newblock In \emph{Proceedings of the 35th International Conference on Machine
  Learning}, volume~80, pages 1587--1596, 2018.
\newblock URL \url{https://proceedings.mlr.press/v80/fujimoto18a.html}.

\bibitem[Fujimoto et~al.(2025)Fujimoto, D'Oro, Zhang, Tian, and
  Rabbat]{fujimoto2025towards}
Scott Fujimoto, Pierluca D'Oro, Amy Zhang, Yuandong Tian, and Michael Rabbat.
\newblock Towards general-purpose model-free reinforcement learning.
\newblock In \emph{International Conference on Learning Representations},
  volume 2025, pages 83509--83552, 2025.

\bibitem[Guo et~al.(2026)Guo, Akinola, Johannsmeier, Hadfield, Gupta, and
  Narang]{sparr}
Yijie Guo, Iretiayo Akinola, Lars Johannsmeier, Hugo Hadfield, Abhishek Gupta,
  and Yashraj Narang.
\newblock {SPARR}: Simulation-based policies with asymmetric real-world
  residuals for assembly.
\newblock \emph{arXiv preprint arXiv:2602.23253}, 2026.

\bibitem[Hu et~al.(2022)Hu, Shen, Wallis, Allen-Zhu, Li, Wang, Wang, and
  Chen]{lora}
Edward~J. Hu, Yelong Shen, Phillip Wallis, Zeyuan Allen-Zhu, Yuanzhi Li, Shean
  Wang, Lu~Wang, and Weizhu Chen.
\newblock \href{https://arxiv.org/abs/2106.09685}{{LoRA}: Low-Rank Adaptation
  of Large Language Models}.
\newblock In \emph{International Conference on Learning Representations}, 2022.

\bibitem[Kalashnikov et~al.(2018)Kalashnikov, Irpan, Pastor, Ibarz, Herzog,
  Jang, Quillen, Holly, Kalakrishnan, Vanhoucke, and Levine]{qtopt}
Dmitry Kalashnikov, Alex Irpan, Peter Pastor, Julian Ibarz, Alexander Herzog,
  Eric Jang, Deirdre Quillen, Ethan Holly, Mrinal Kalakrishnan, Vincent
  Vanhoucke, and Sergey Levine.
\newblock \href{https://proceedings.mlr.press/v87/kalashnikov18a.html}{Scalable
  Deep Reinforcement Learning for Vision-Based Robotic Manipulation}.
\newblock In \emph{Proceedings of The 2nd Conference on Robot Learning},
  volume~87, pages 651--673, 2018.

\bibitem[Kim et~al.(2026)Kim, Yi, McAllister, Choi, Singh, Cao, Goldberg,
  Abbeel, Sferrazza, and Kanazawa]{qf3}
Chung~Min Kim, Brent Yi, David McAllister, Hongsuk Choi, Himanshu~Gaurav Singh,
  Jinkun Cao, Ken Goldberg, Pieter Abbeel, Carmelo Sferrazza, and Angjoo
  Kanazawa.
\newblock \href{https://arxiv.org/abs/2610.08789}{{QF3}: Fast Flow {RL} with
  Filtered Q-Gradients}.
\newblock \emph{arXiv preprint arXiv:2610.08789}, 2026.

\bibitem[Kober and Peters(2008)]{power}
Jens Kober and Jan Peters.
\newblock
  \href{https://proceedings.neurips.cc/paper/2008/hash/3df1d4b96d8976ff5986393e8767f5b2-Abstract.html}{Policy
  Search for Motor Primitives in Robotics}.
\newblock In \emph{Advances in Neural Information Processing Systems
  (NeurIPS)}, volume~21, pages 849--856, 2008.

\bibitem[Lee et~al.(2026)Lee, Wagenmaker, Pertsch, Liang, Levine, and
  Finn]{roboreward}
Tony Lee, Andrew Wagenmaker, Karl Pertsch, Percy Liang, Sergey Levine, and
  Chelsea Finn.
\newblock \href{https://arxiv.org/abs/2601.00675}{{RoboReward}: General-Purpose
  Vision-Language Reward Models for Robotics}.
\newblock \emph{arXiv preprint arXiv:2601.00675}, 2026.

\bibitem[Lei et~al.(2025)Lei, Li, Yu, Wei, Guo, Jiang, Wang, Liang, and
  Xu]{lei2025rl}
Kun Lei, Huanyu Li, Dongjie Yu, Zhenyu Wei, Lingxiao Guo, Zhennan Jiang, Ziyu
  Wang, Shiyu Liang, and Huazhe Xu.
\newblock {RL-100}: Performant robotic manipulation with real-world
  reinforcement learning.
\newblock \emph{arXiv preprint arXiv:2510.14830}, 2025.

\bibitem[Levine et~al.(2016)Levine, Finn, Darrell, and Abbeel]{gps}
Sergey Levine, Chelsea Finn, Trevor Darrell, and Pieter Abbeel.
\newblock \href{http://jmlr.org/papers/v17/15-522.html}{End-to-End Training of
  Deep Visuomotor Policies}.
\newblock \emph{Journal of Machine Learning Research}, 17\penalty0
  (39):\penalty0 1--40, 2016.

\bibitem[Li and Levine(2026)]{li2026q}
Qiyang Li and Sergey Levine.
\newblock {Q}-learning with adjoint matching.
\newblock \emph{arXiv preprint arXiv:2601.14234}, 2026.

\bibitem[Liang et~al.(2026)Liang, Korkmaz, Zhang, Hwang, Anwar, Kaushik, Shah,
  Huang, Zettlemoyer, Fox, Xiang, Li, Bobu, Gupta, Tu, B{\i}y{\i}k, and
  Zhang]{robometer}
Anthony Liang, Yigit Korkmaz, Jiahui Zhang, Minyoung Hwang, Abrar Anwar,
  Sidhant Kaushik, Aditya Shah, Alex~S. Huang, Luke Zettlemoyer, Dieter Fox,
  Yu~Xiang, Anqi Li, Andreea Bobu, Abhishek Gupta, Stephen Tu, Erdem
  B{\i}y{\i}k, and Jesse Zhang.
\newblock \href{https://arxiv.org/abs/2603.02115}{{Robometer}: Scaling
  General-Purpose Robotic Reward Models via Trajectory Comparisons}.
\newblock \emph{arXiv preprint arXiv:2603.02115}, 2026.

\bibitem[Luo et~al.(2024)Luo, Hu, Xu, Tan, Berg, Sharma, Schaal, Finn, Gupta,
  and Levine]{serl}
Jianlan Luo, Zheyuan Hu, Charles Xu, You~Liang Tan, Jacob Berg, Archit Sharma,
  Stefan Schaal, Chelsea Finn, Abhishek Gupta, and Sergey Levine.
\newblock \href{https://doi.org/10.1109/icra57147.2024.10610040}{{SERL}: A
  Software Suite for Sample-Efficient Robotic Reinforcement Learning}.
\newblock In \emph{2024 IEEE International Conference on Robotics and
  Automation (ICRA)}, pages 16961--16969, 2024.
\newblock \doi{10.1109/icra57147.2024.10610040}.

\bibitem[Luo et~al.(2025)Luo, Xu, Wu, and Levine]{hilserl}
Jianlan Luo, Charles Xu, Jeffrey Wu, and Sergey Levine.
\newblock \href{https://doi.org/10.1126/scirobotics.ads5033}{Precise and
  Dexterous Robotic Manipulation via Human-in-the-Loop Reinforcement Learning}.
\newblock \emph{Science Robotics}, 10\penalty0 (105):\penalty0 eads5033, 2025.
\newblock \doi{10.1126/scirobotics.ads5033}.

\bibitem[Ma et~al.(2023{\natexlab{a}})Ma, Kumar, Zhang, Bastani, and
  Jayaraman]{liv}
Yecheng~Jason Ma, Vikash Kumar, Amy Zhang, Osbert Bastani, and Dinesh
  Jayaraman.
\newblock \href{https://arxiv.org/abs/2306.00958}{{LIV}: Language-Image
  Representations and Rewards for Robotic Control}.
\newblock In \emph{International Conference on Machine Learning (ICML)},
  2023{\natexlab{a}}.

\bibitem[Ma et~al.(2023{\natexlab{b}})Ma, Sodhani, Jayaraman, Bastani, Kumar,
  and Zhang]{vip}
Yecheng~Jason Ma, Shagun Sodhani, Dinesh Jayaraman, Osbert Bastani, Vikash
  Kumar, and Amy Zhang.
\newblock \href{https://arxiv.org/abs/2210.00030}{{VIP}: Towards Universal
  Visual Reward and Representation via Value-Implicit Pre-Training}.
\newblock In \emph{International Conference on Learning Representations
  (ICLR)}, 2023{\natexlab{b}}.

\bibitem[Ma et~al.(2024)Ma, Liang, Wang, Huang, Bastani, Jayaraman, Zhu, Fan,
  and Anandkumar]{eureka}
Yecheng~Jason Ma, William Liang, Guanzhi Wang, De-An Huang, Osbert Bastani,
  Dinesh Jayaraman, Yuke Zhu, Linxi~``Jim'' Fan, and Anima Anandkumar.
\newblock \href{https://arxiv.org/abs/2310.12931}{{Eureka}: Human-Level Reward
  Design via Coding Large Language Models}.
\newblock In \emph{International Conference on Learning Representations
  (ICLR)}, 2024.

\bibitem[Ma et~al.(2025)Ma, Hejna, Wahid, Fu, Shah, Liang, Xu, Kirmani, Xu,
  Driess, Xiao, Tompson, Bastani, Jayaraman, Yu, Zhang, Sadigh, and Xia]{gvl}
Yecheng~Jason Ma, Joey Hejna, Ayzaan Wahid, Chuyuan~Kelly Fu, Dhruv Shah, Jacky
  Liang, Zhuo Xu, Sean Kirmani, Peng Xu, Danny Driess, Ted Xiao, Jonathan
  Tompson, Osbert Bastani, Dinesh Jayaraman, Wenhao Yu, Tingnan Zhang, Dorsa
  Sadigh, and Fei Xia.
\newblock \href{https://arxiv.org/abs/2411.04549}{Vision Language Models are
  In-Context Value Learners}.
\newblock In \emph{International Conference on Learning Representations
  (ICLR)}, 2025.

\bibitem[Memmel et~al.(2026)Memmel, Yin, Rutia, Wadhwa, Li, Angeloff, Goyal,
  Zhang, Fox, Ramos, Li, and Gupta]{dna}
Marius Memmel, Shawn Yin, Urvi Rutia, Angad Wadhwa, Eldon Li, Gavin Angeloff,
  Ankit Goyal, Jesse Zhang, Dieter Fox, Fabio Ramos, Anqi Li, and Abhishek
  Gupta.
\newblock \href{https://arxiv.org/abs/2611.03622}{{D\&A}: Decoupling
  Description and Assessment Enables {VLMs} as Zero-Shot Robotic Reward
  Models}.
\newblock \emph{arXiv preprint arXiv:2611.03622}, 2026.

\bibitem[Mesnard et~al.(2020)Mesnard, Weber, Viola, Thakoor, Saade,
  Harutyunyan, Dabney, Stepleton, Heess, Guez, et~al.]{cca}
Thomas Mesnard, Th{\'e}ophane Weber, Fabio Viola, Shantanu Thakoor, Alaa Saade,
  Anna Harutyunyan, Will Dabney, Tom Stepleton, Nicolas Heess, Arthur Guez,
  et~al.
\newblock Counterfactual credit assignment in model-free reinforcement
  learning.
\newblock \emph{arXiv preprint arXiv:2011.09464}, 2020.

\bibitem[Nagabandi et~al.(2020)Nagabandi, Konolige, Levine, and Kumar]{pddm}
Anusha Nagabandi, Kurt Konolige, Sergey Levine, and Vikash Kumar.
\newblock \href{https://proceedings.mlr.press/v100/nagabandi20a.html}{Deep
  Dynamics Models for Learning Dexterous Manipulation}.
\newblock In \emph{Proceedings of the Conference on Robot Learning (CoRL)},
  volume 100, pages 1101--1112. PMLR, 2020.

\bibitem[Nair et~al.(2020)Nair, Gupta, Dalal, and Levine]{awac}
Ashvin Nair, Abhishek Gupta, Murtaza Dalal, and Sergey Levine.
\newblock \href{https://arxiv.org/abs/2006.09359}{{AWAC}: Accelerating Online
  Reinforcement Learning with Offline Datasets}.
\newblock \emph{arXiv preprint arXiv:2006.09359}, 2020.

\bibitem[Ng et~al.(1999)Ng, Harada, and Russell]{shaping}
Andrew~Y. Ng, Daishi Harada, and Stuart Russell.
\newblock
  \href{https://people.eecs.berkeley.edu/~pabbeel/cs287-fa09/readings/NgHaradaRussell-shaping-ICML1999.pdf}{Policy
  Invariance Under Reward Transformations: Theory and Application to Reward
  Shaping}.
\newblock In \emph{International Conference on Machine Learning}, 1999.

\bibitem[Oberai et~al.(2026)Oberai, Park, and Levine]{rql}
Aditya Oberai, Seohong Park, and Sergey Levine.
\newblock Reversal {Q}-learning.
\newblock \emph{arXiv preprint arXiv:2606.17551}, 2026.

\bibitem[{OpenAI}(2026)]{astra}
{OpenAI}.
\newblock \href{https://openai.com/index/gpt-6-astra/}{{GPT-6 Astra}: A New
  Generation of Intelligence}, 2026.

\bibitem[Park et~al.(2025)Park, Li, and Levine]{fql}
Seohong Park, Qiyang Li, and Sergey Levine.
\newblock Flow {Q}-learning.
\newblock \emph{arXiv preprint arXiv:2502.02538}, 2025.

\bibitem[Patil et~al.(2026)Patil, Nakamoto, Agarwal, Saxena, Zhang,
  Anantharaman, Winston, Pan, Chen, Huang, Temel, Kroemer, Levine, Gupta, Dai,
  Shah, and Simchowitz]{ogpo}
Sarvesh Patil, Mitsuhiko Nakamoto, Manan Agarwal, Shashwat Saxena, Jesse Zhang,
  Giri Anantharaman, Cleah Winston, Chaoyi Pan, Douglas Chen, Nai-Chieh Huang,
  Zeynep Temel, Oliver Kroemer, Sergey Levine, Abhishek Gupta, Hongkai Dai,
  Paarth Shah, and Max Simchowitz.
\newblock \href{https://arxiv.org/abs/2605.03065}{{OGPO}: Sample Efficient
  Full-Finetuning of Generative Control Policies}.
\newblock \emph{arXiv preprint arXiv:2605.03065}, 2026.

\bibitem[Peebles and Xie(2023)]{Peebles2022ScalableDM}
William~S. Peebles and Saining Xie.
\newblock Scalable diffusion models with transformers.
\newblock In \emph{2023 IEEE/CVF International Conference on Computer Vision
  (ICCV)}, pages 4172--4182, 2023.

\bibitem[Peng et~al.(2019)Peng, Kumar, Zhang, and Levine]{awr}
Xue~Bin Peng, Aviral Kumar, Grace Zhang, and Sergey Levine.
\newblock \href{https://arxiv.org/abs/1910.00177}{Advantage-Weighted
  Regression: Simple and Scalable Off-Policy Reinforcement Learning}.
\newblock \emph{arXiv preprint arXiv:1910.00177}, 2019.

\bibitem[Perez et~al.(2017)Perez, Strub, de~Vries, Dumoulin, and
  Courville]{Perez2017FiLMVR}
Ethan Perez, Florian Strub, Harm de~Vries, Vincent Dumoulin, and Aaron~C.
  Courville.
\newblock {FiLM}: Visual reasoning with a general conditioning layer.
\newblock \emph{arXiv preprint arXiv:1709.07871}, 2017.

\bibitem[Peters and Schaal(2007)]{rwr}
Jan Peters and Stefan Schaal.
\newblock \href{https://doi.org/10.1145/1273496.1273590}{Reinforcement Learning
  by Reward-Weighted Regression for Operational Space Control}.
\newblock In \emph{Proceedings of the 24th International Conference on Machine
  Learning (ICML)}, pages 745--750, 2007.

\bibitem[Peters et~al.(2010)Peters, M{\"u}lling, and Alt{\"u}n]{reps}
Jan Peters, Katharina M{\"u}lling, and Yasemin Alt{\"u}n.
\newblock \href{https://ojs.aaai.org/index.php/AAAI/article/view/7727}{Relative
  Entropy Policy Search}.
\newblock In \emph{Proceedings of the AAAI Conference on Artificial
  Intelligence}, volume~24, pages 1607--1612, 2010.

\bibitem[Pinto et~al.(2018)Pinto, Andrychowicz, Welinder, Zaremba, and
  Abbeel]{asymmetric}
Lerrel Pinto, Marcin Andrychowicz, Peter Welinder, Wojciech Zaremba, and Pieter
  Abbeel.
\newblock \href{https://roboticsproceedings.org/rss14/p08.html}{Asymmetric
  Actor Critic for Image-Based Robot Learning}.
\newblock In \emph{Robotics: Science and Systems}, 2018.
\newblock \doi{10.15607/RSS.2018.XIV.008}.

\bibitem[Radford et~al.(2021)Radford, Kim, Hallacy, Ramesh, Goh, Agarwal,
  Sastry, Askell, Mishkin, Clark, Krueger, and Sutskever]{clip}
Alec Radford, Jong~Wook Kim, Chris Hallacy, Aditya Ramesh, Gabriel Goh,
  Sandhini Agarwal, Girish Sastry, Amanda Askell, Pamela Mishkin, Jack Clark,
  Gretchen Krueger, and Ilya Sutskever.
\newblock Learning transferable visual models from natural language
  supervision.
\newblock In \emph{International Conference on Machine Learning}, 2021.

\bibitem[Saxena et~al.(2026)Saxena, Goel, Venkataraman, Patil, and
  Simchowitz]{vadar}
Shashwat Saxena, Mehul Goel, Sreyas Venkataraman, Sarvesh Patil, and Max
  Simchowitz.
\newblock Vadar: Implicit goal conditioning via value disaggregation.
\newblock \emph{arXiv preprint arXiv:2610.26629}, 2026.

\bibitem[Shi et~al.(2026)Shi, Shi, Hebbar, Zhao, Amarnath, Su, Bahl, and
  Pathak]{shi2026flowdpg}
Kexin Shi, Junyao Shi, Poorvi Hebbar, Zhuolun Zhao, Tarun Amarnath, Yifan Su,
  Shikhar Bahl, and Deepak Pathak.
\newblock {FlowDPG}: Deterministic policy gradient on flow matching policies
  for real-world manipulation.
\newblock \emph{arXiv preprint arXiv:2606.22303}, 2026.

\bibitem[Silver et~al.(2019)Silver, Allen, Tenenbaum, and Kaelbling]{residual}
Tom Silver, Kelsey Allen, Josh Tenenbaum, and Leslie Kaelbling.
\newblock \href{https://arxiv.org/abs/1812.06298}{Residual Policy Learning}.
\newblock \emph{arXiv preprint arXiv:1812.06298}, 2019.

\bibitem[Sim{\'e}oni et~al.(2025)Sim{\'e}oni, Vo, Seitzer, Baldassarre, Oquab,
  Jose, Khalidov, Szafraniec, Yi, Ramamonjisoa, Massa, Haziza, Wehrstedt, Wang,
  Darcet, Moutakanni, Sentana, Roberts, Vedaldi, Tolan, Brandt, Couprie,
  Mairal, J{\'e}gou, Labatut, and Bojanowski]{dinov3}
Oriane Sim{\'e}oni, Huy~V. Vo, Maximilian Seitzer, Federico Baldassarre, Maxime
  Oquab, Cijo Jose, Vasil Khalidov, Marc Szafraniec, Seungeun Yi, Michael
  Ramamonjisoa, Francisco Massa, Daniel Haziza, Luca Wehrstedt, Jian-Yuan Wang,
  Timoth{\'e}e Darcet, Th{\'e}o Moutakanni, Leonel Sentana, Claire Roberts,
  Andrea Vedaldi, Jamie Tolan, John Brandt, Camille Couprie, Julien Mairal,
  Herv{\'e} J{\'e}gou, Patrick Labatut, and Piotr Bojanowski.
\newblock {DINOv3}, 2025.

\bibitem[Sutton and Barto(1998)]{sutton1998reinforcement}
Richard~S. Sutton and Andrew~G. Barto.
\newblock
  \emph{\href{https://mitpress.mit.edu/9780262193986/reinforcement-learning/}{Reinforcement
  learning: An introduction}}.
\newblock MIT Press, 1998.

\bibitem[Tan et~al.(2025)Tan, Chen, Xu, Wang, Ji, Chi, Lyu, Zhao, Chen, Co,
  Xie, Yao, Wang, Wang, and Zhang]{robodopamine}
Huajie Tan, Sixiang Chen, Yijie Xu, Zixiao Wang, Yuheng Ji, Cheng Chi, Yaoxu
  Lyu, Zhongxia Zhao, Xiansheng Chen, Peterson Co, Shaoxuan Xie, Guocai Yao,
  Pengwei Wang, Zhongyuan Wang, and Shanghang Zhang.
\newblock \href{https://arxiv.org/abs/2512.23703}{{Robo-Dopamine}: General
  Process Reward Modeling for High-Precision Robotic Manipulation}.
\newblock \emph{arXiv preprint arXiv:2512.23703}, 2025.

\bibitem[van Hasselt et~al.(2018)van Hasselt, Doron, Strub, Hessel, Sonnerat,
  and Modayil]{van2018deep}
Hado van Hasselt, Yotam Doron, Florian Strub, Matteo Hessel, Nicolas Sonnerat,
  and Joseph Modayil.
\newblock \href{https://arxiv.org/abs/1812.02648}{Deep reinforcement learning
  and the deadly triad}.
\newblock \emph{arXiv preprint arXiv:1812.02648}, 2018.

\bibitem[Venkatraman et~al.(2026)Venkatraman, Dinot, and Aitchison]{lecritique}
Siddarth Venkatraman, Matthieu Dinot, and Laurence Aitchison.
\newblock Le critique: Privileged value functions for {LLM} reinforcement
  learning.
\newblock \emph{arXiv preprint arXiv:2608.16739}, 2026.

\bibitem[Wagenmaker et~al.(2025)Wagenmaker, Zhang, Nakamoto, Park, Yagoub,
  Nagabandi, Gupta, and Levine]{dsrl}
Andrew Wagenmaker, Yunchu Zhang, Mitsuhiko Nakamoto, Seohong Park, Waleed
  Yagoub, Anusha Nagabandi, Abhishek Gupta, and Sergey Levine.
\newblock \href{https://proceedings.mlr.press/v305/wagenmaker25a.html}{Steering
  Your Diffusion Policy with Latent Space Reinforcement Learning}.
\newblock In \emph{Proceedings of The 9th Conference on Robot Learning}, volume
  305, pages 258--282, 2025.

\bibitem[Wang et~al.(2024)Wang, Sun, Zhang, Xian, B{\i}y{\i}k, Held, and
  Erickson]{rl-vlm-f}
Yufei Wang, Zhanyi Sun, Jesse Zhang, Zhou Xian, Erdem B{\i}y{\i}k, David Held,
  and Zackory Erickson.
\newblock \href{https://arxiv.org/abs/2402.03681}{{RL-VLM-F}: Reinforcement
  Learning from Vision Language Foundation Model Feedback}.
\newblock In \emph{International Conference on Machine Learning (ICML)}, 2024.

\bibitem[Wu et~al.(2023)Wu, Escontrela, Hafner, Abbeel, and
  Goldberg]{daydreamer}
Philipp Wu, Alejandro Escontrela, Danijar Hafner, Pieter Abbeel, and Ken
  Goldberg.
\newblock \href{https://proceedings.mlr.press/v205/wu23c.html}{{DayDreamer}:
  World Models for Physical Robot Learning}.
\newblock In \emph{Proceedings of the 6th Conference on Robot Learning (CoRL)},
  volume 205, pages 2226--2240. PMLR, 2023.

\bibitem[Xiao et~al.(2026)Xiao, Lin, Peng, Xue, He, Xie, Hu, Wu, Luo, Fan, Shi,
  and Zhu]{pld}
Wenli Xiao, Haotian Lin, Andy Peng, Haoru Xue, Tairan He, Yuqi Xie, Fengyuan
  Hu, Jimmy Wu, Zhengyi Luo, Linxi~``Jim'' Fan, Guanya Shi, and Yuke Zhu.
\newblock \href{https://arxiv.org/abs/2511.00091}{Self-Improving
  Vision-Language-Action Models with Data Generation via Residual {RL}}.
\newblock In \emph{International Conference on Learning Representations}, 2026.

\bibitem[Xie et~al.(2024)Xie, Zhao, Wu, Liu, Luo, Zhong, Yang, and
  Yu]{text2reward}
Tianbao Xie, Siheng Zhao, Chen~Henry Wu, Yitao Liu, Qian Luo, Victor Zhong,
  Yanchao Yang, and Tao Yu.
\newblock \href{https://arxiv.org/abs/2309.11489}{{Text2Reward}: Reward Shaping
  with Language Models for Reinforcement Learning}.
\newblock In \emph{International Conference on Learning Representations
  (ICLR)}, 2024.

\bibitem[Xu et~al.(2026{\natexlab{a}})Xu, Springenberg, Equi, Amin, Esmail,
  Levine, and Ke]{rlt}
Charles Xu, Jost~Tobias Springenberg, Michael Equi, Ali Amin, Adnan Esmail,
  Sergey Levine, and Liyiming Ke.
\newblock \href{https://arxiv.org/abs/2604.23073}{{RL} Token: Bootstrapping
  Online {RL} with Vision-Language-Action Models}.
\newblock \emph{arXiv preprint arXiv:2604.23073}, 2026{\natexlab{a}}.

\bibitem[Xu et~al.(2026{\natexlab{b}})Xu, Jin, Zhou, Liu, Chen, Cheng, Hu, Co,
  Luo, Tan, and Zhang]{robodopamine2}
Yijie Xu, Haopeng Jin, Run Zhou, Shengbang Liu, Sixiang Chen, Hongyang Cheng,
  Sicheng Hu, Peterson Co, Jinwen Luo, Huajie Tan, and Shanghang Zhang.
\newblock \href{https://arxiv.org/abs/2608.15680}{{Robo-Dopamine 2.0}:
  History-Conditioned and {OOD}-Aware Process Reward Modeling for Robotic
  Manipulation}.
\newblock \emph{arXiv preprint arXiv:2608.15680}, 2026{\natexlab{b}}.

\bibitem[Yang et~al.(2023)Yang, Huang, Lei, Zhong, Yang, Fang, Wen, Zhou, and
  Lin]{yang2023policy}
Long Yang, Zhixiong Huang, Fenghao Lei, Yucun Zhong, Yiming Yang, Cong Fang,
  Shiting Wen, Binbin Zhou, and Zhouchen Lin.
\newblock Policy representation via diffusion probability model for
  reinforcement learning.
\newblock \emph{arXiv preprint arXiv:2305.13122}, 2023.

\bibitem[Yuan et~al.(2025)Yuan, Mu, Tao, Fang, Zhang, and Su]{decorator}
Xiu Yuan, Tongzhou Mu, Stone Tao, Yunhao Fang, Mengke Zhang, and Hao Su.
\newblock \href{https://arxiv.org/abs/2412.13630}{Policy Decorator:
  Model-Agnostic Online Refinement for Large Policy Model}.
\newblock In \emph{International Conference on Learning Representations}, 2025.

\bibitem[Zhai et~al.(2025)Zhai, Zhang, Zhang, Huang, Zhang, Zhou, Zhang, Liu,
  Lin, and Pang]{vlac}
Shaopeng Zhai, Qi~Zhang, Tianyi Zhang, Fuxian Huang, Haoran Zhang, Ming Zhou,
  Shengzhe Zhang, Litao Liu, Sixu Lin, and Jiangmiao Pang.
\newblock \href{https://arxiv.org/abs/2509.15937}{A
  Vision-Language-Action-Critic Model for Robotic Real-World Reinforcement
  Learning}.
\newblock \emph{arXiv preprint arXiv:2509.15937}, 2025.

\bibitem[Zhang et~al.(2025{\natexlab{a}})Zhang, Luo, Anwar, Sontakke, Lim,
  Thomason, B{\i}y{\i}k, and Zhang]{rewind}
Jiahui Zhang, Yusen Luo, Abrar Anwar, Sumedh~Anand Sontakke, Joseph~J. Lim,
  Jesse Thomason, Erdem B{\i}y{\i}k, and Jesse Zhang.
\newblock \href{https://arxiv.org/abs/2505.10911}{{ReWiND}: Language-Guided
  Rewards Teach Robot Policies without New Demonstrations}.
\newblock \emph{arXiv preprint arXiv:2505.10911}, 2025{\natexlab{a}}.

\bibitem[Zhang et~al.(2025{\natexlab{b}})Zhang, Yu, Su, and
  Wang]{zhang2026reinflow}
Tonghe Zhang, Chao Yu, Sichang Su, and Yu~Wang.
\newblock {ReinFlow}: Fine-tuning flow matching policy with online
  reinforcement learning.
\newblock \emph{Advances in Neural Information Processing Systems},
  38:\penalty0 106282--106319, 2025{\natexlab{b}}.

\end{thebibliography}
\endgroup

\clearpage
\appendix
\section{Task Descriptions, Rewards, Subtasks, and State Attributes}
\label{app:semantic-vocabularies}
\label{app:task-rewards}

All seven real-world tasks are performed on a bimanual I2RT-YAM robot using an overhead camera and two wrist-mounted cameras:
\begin{itemize}
  \setlength{\itemsep}{2pt}\setlength{\parskip}{0pt}\setlength{\parsep}{0pt}
  \item \textbf{Load dishes into a dishrack.} Two plastic plates on the tabletop beside a wire dishrack. \emph{Completion:} Both plates are released and standing independently inside the dishrack.
  \item \textbf{Take a credit card out of a card holder.} An open card holder with a credit card inside a thin transparent sleeve, beside a receiving bin. \emph{Completion:} The card is fully extracted from its sleeve and released inside the receiving bin.
  \item \textbf{Install a phone into a protective case.} A smartphone and a snug protective case separated on the tabletop. \emph{Completion:} The phone is fully seated inside the protective case in the correct orientation with no protruding corners or edges.
  \item \textbf{Unscrew a bottle cap.} A capped plastic water bottle resting on the tabletop. \emph{Completion:} The cap is completely detached from the threaded neck of the bottle.
  \item \textbf{Take multiple credit cards out of a card holder.} A book-style card holder with credit cards stored across successive transparent sleeves, beside a receiving bin. \emph{Completion:} Two cards from successive sleeves are extracted and released inside the receiving bin.
  \item \textbf{Clean up empty bottles from a table into a bin.} Five empty plastic bottles on the tabletop and a trash bin. \emph{Completion:} All five bottles are released inside the bin below its rim.
  \item \textbf{Place snacks into a paper bag.} Four packaged snacks on the tabletop beside an upright paper bag. \emph{Completion:} All four snack packages are released inside and supported by the paper bag.
\end{itemize}

Table~\ref{tab:task-rewards} summarizes the reward rules, semantic subtasks $\mathcal{G}$, and high-level state attributes $\mathcal{L}$ across both real-world and simulation tasks.

{\footnotesize\setlength{\tabcolsep}{4pt}\renewcommand{\arraystretch}{1.10}%
\begin{xltabular}{\linewidth}{@{}
>{\raggedright\arraybackslash}p{.24\linewidth}
>{\raggedright\arraybackslash}p{.32\linewidth}
>{\raggedright\arraybackslash}p{.15\linewidth}
>{\raggedright\arraybackslash}X@{}}
\caption{\textbf{Reward rules, semantic subtasks $\mathcal{G}$, and high-level
state attributes $\mathcal{L}$.}}
\label{tab:task-rewards} \\
\toprule
Task & Reward rule & Subtasks $\mathcal{G}$ & State attributes $\mathcal{L}$ \\
\midrule
\endfirsthead
\multicolumn{4}{@{}l}{\footnotesize\textit{Table~\thetable\ (continued)}} \\[3pt]
\toprule
Task & Reward rule & Subtasks $\mathcal{G}$ & State attributes $\mathcal{L}$ \\
\midrule
\endhead
\midrule
\multicolumn{4}{r@{}}{\footnotesize\textit{Continued on next page}} \\
\endfoot
\bottomrule
\endlastfoot
\multicolumn{4}{@{}l}{\textit{Real world}} \\*
\addlinespace[2pt]
Load dishes into a dishrack
& +1 for each plate successfully placed upright in the rack.
& Place plate in rack
& Picking and Placing; Poor placement; Upright, well-registered placement \\
\addlinespace[3pt]
Take a credit card out of a card holder
& +1 when the card is fully extracted; +1 when released into the bin.
& Extract; Transport
& = $\mathcal{G}$ \\
\addlinespace[3pt]
Install a phone into a protective case
& +1 for a fully seated phone in the correct orientation.
& Install phone in case
& Approaching; Resting on edge; Seated in case \\
\addlinespace[3pt]
Unscrew a bottle cap
& +1 when the cap is completely removed.
& Unscrew cap
& Approaching; Cap facing down; Cap facing up \\
\addlinespace[3pt]
Take multiple credit cards out of a card holder
& +1 for each completed extraction, transport, or page flip.
& Extract; Transport; Flip
& = $\mathcal{G}$ \\
\addlinespace[3pt]
Clean up empty bottles from a table into a bin
& +1 for each distinct bottle delivered into the bin; five bottles per episode.
& Place bottle in bin
& = $\mathcal{G}$ \\
\addlinespace[3pt]
Place snacks into a paper bag
& +1 for each snack placed into the paper bag; four snacks per episode.
& Place snack in bag
& = $\mathcal{G}$ \\
\midrule
\multicolumn{4}{@{}l}{\textit{Simulation}} \\*
\addlinespace[2pt]
Throw bottles
& +1 on each bottle's first detected entry into the bin.
& Place bottle in bin
&  = $\mathcal{G}$  \\
\addlinespace[3pt]
Load dishes
& +1 when a distinct plate first satisfies the upright-in-rack completion test.
& Place plate in rack
& = $\mathcal{G}$ \\
\addlinespace[3pt]
Handoff
& +1 for the first stable donor grasp, +1 for the first verified handover, and +1 for completing the final delivery goal.
& Grasp; hand over; deliver
&  = $\mathcal{G}$ \\
\end{xltabular}}

\section{Base Policy Checkpoint and Behavior-Cloning Finetuning}
\label{app:base-finetuning}

Across our real-world experiments, all base policies start from the
open-source \texttt{vla\_200k\_v2} ABC-VLA checkpoint (pretrained on the
\texttt{xdof} data mixture), defined in the public ABC
repository.\footnote{\href{https://github.com/amazon-far/abc/blob/d0832d12651d1b260a652861a14648dc5f3660c7/prepare.py\#L86-L91}{\nolinkurl{https://github.com/amazon-far/abc/blob/d0832d12651d1b260a652861a14648dc5f3660c7/prepare.py\#L86-L91}}}
Per-task behavior-cloning (BC) finetuning details on ABC-130K~\cite{abc} prior
to RL are summarized in Table~\ref{tab:base-finetuning}.

{\footnotesize\setlength{\tabcolsep}{4pt}\renewcommand{\arraystretch}{1.14}%
\begin{xltabular}{\linewidth}{@{}>{\raggedright\arraybackslash}Xcccccc@{}}
\caption{\textbf{Base policy checkpoint and single-task behavior-cloning (BC) finetuning details.}
All real-world policies initialize from the open-source ABC-VLA
\texttt{vla\_200k\_v2} checkpoint. The credit-card extraction and phone case
tasks undergo single-task BC finetuning on ABC-130K~\cite{abc} before RL; all
other real-world tasks start directly from the pretrained checkpoint.}
\label{tab:base-finetuning} \\
\toprule
Task & \shortstack{Pretrained\\checkpoint} & \shortstack{Gradient\\steps} & \shortstack{Batch\\size} & Optimizer & \shortstack{Learning\\rate} & \shortstack{Weight\\decay} \\
\midrule
\endfirsthead
\multicolumn{7}{@{}l}{\footnotesize\textit{Table~\thetable\ (continued)}} \\[3pt]
\toprule
Task & \shortstack{Pretrained\\checkpoint} & \shortstack{Gradient\\steps} & \shortstack{Batch\\size} & Optimizer & \shortstack{Learning\\rate} & \shortstack{Weight\\decay} \\
\midrule
\endhead
\midrule
\multicolumn{7}{r@{}}{\footnotesize\textit{Continued on next page}} \\
\endfoot
\bottomrule
\endlastfoot
Take a credit card out of a card holder
& \texttt{vla\_200k\_v2} & 15,000 & 1,152 & AdamW & $1\times 10^{-5}$ & 0.01 \\
\addlinespace[2pt]
Take multiple credit cards out of a card holder
& \texttt{vla\_200k\_v2} & 15,000 & 1,152 & AdamW & $1\times 10^{-5}$ & 0.01 \\
\addlinespace[2pt]
Install a phone into a protective case
& \texttt{vla\_200k\_v2} & 10,000 & 1,152 & AdamW & $1\times 10^{-5}$ & 0.01 \\
\addlinespace[2pt]
All other real-world tasks
& \texttt{vla\_200k\_v2} & 0 & -- & -- & -- & -- \\
\end{xltabular}}

\section{RL Hyperparameters}
\label{app:hyperparameters}
Table~\ref{tab:real-rl-schedules} presents our hyperparameters for RL training across all seven real-world tasks. We find that number of critic updates per iteration is the most important hyperparameter. As tasks get harder, we advise to collect more episodes per iteration and perform fewer critic updates per iteration. This reduces possible critic overfitting, which we found as the biggest failure mode of our RL runs. All runs use 1 H200 node (8 GPUs).

{\footnotesize\setlength{\tabcolsep}{3pt}\renewcommand{\arraystretch}{1.20}%
\renewcommand{\tabularxcolumn}[1]{m{#1}}%
\begin{xltabular}{\linewidth}{@{}>{\raggedright\arraybackslash}p{3.05cm}*{7}{>{\centering\arraybackslash}X}@{}}
\caption{\textbf{Real-world RL hyperparameters across all seven tasks.} Robot rollout time reports full-run execution time in minutes, excluding resets, learner updates, and evaluation.}
\label{tab:real-rl-schedules}
\label{tab:real-rl-optimization}
\label{tab:real-rl-discounts} \\
\toprule
Hyperparameter
& Clean up empty bottles from a table into a bin
& Load dishes into a dishrack
& Unscrew a bottle cap
& Take a credit card out of a card holder
& Install a phone into a protective case
& Take multiple credit cards out of a card holder
& Place snacks into a paper bag \\
\midrule
\endfirsthead
\multicolumn{8}{@{}l}{\footnotesize\textit{Table~\thetable\ (continued)}} \\[3pt]
\toprule
Hyperparameter
& Clean up empty bottles from a table into a bin
& Load dishes into a dishrack
& Unscrew a bottle cap
& Take a credit card out of a card holder
& Install a phone into a protective case
& Take multiple credit cards out of a card holder
& Place snacks into a paper bag \\
\midrule
\endhead
\midrule
\multicolumn{8}{r@{}}{\footnotesize\textit{Continued on next page}} \\
\endfoot
\bottomrule
\endlastfoot
\multicolumn{8}{@{}l}{\textit{Data collection and update budgets}} \\*
\addlinespace[2pt]
Robot rollout time (min) & 130 & 66 & 53 & 352 & 167 & 389 & 26 \\
Episodes per batch & 16 & 16 & 8 & 16 & 8 & 16 & 8 \\
Replay size (chunks) & 9,000 & 9,000 & 10,000 & 9,000 & 50,000 & 50,000 & 10,000 \\
Critic / actor updates & 1,600 / 200 & 1,600 / 200 & 80 / 40 & 80 / 40 & 80 / 40 & 80 / 40 & 80 / 40 \\
\addlinespace[6pt]
\multicolumn{8}{@{}l}{\textit{Optimization}} \\*
\addlinespace[2pt]
Batch size (critic / actor) & 64 / 256 & 64 / 256 & 256 / 8,192 & 256 / 4,096 & 256 / 8,192 & 256 / 8,192 & 256 / 8,192 \\
Actor learning rate & $4.5\!\times\!10^{-5}$ & $4.5\!\times\!10^{-5}$ & $2\!\times\!10^{-4}$ & $2\!\times\!10^{-4}$ & $2\!\times\!10^{-4}$ & $2\!\times\!10^{-4}$ & $2\!\times\!10^{-4}$ \\
Clipping parameter $\epsilon$ & 0.01 & 0.01 & 0.001 & 0.01 & 0.01 & 0.01 & 0.001 \\
\addlinespace[6pt]
\multicolumn{8}{@{}l}{\textit{Discounts and replay sampling}} \\*
\addlinespace[2pt]
Discount $\gamma$
& 0.990
& 0.995
& 0.999
& \shortstack{Extract: 0.997\\Transp.: 0.992}
& 0.999
& \shortstack{Ext., Flip: 0.998\\Transp.: 0.992}
& 0.999 \\
Actor sampling & Uniform & Uniform & Uniform & Equal subtasks & Uniform & Equal subtasks & Uniform \\
\end{xltabular}}

\section{QF3 and OGPO by Environment Steps}
\label{app:qf3}
\label{app:flow-efficiency}

\begin{figure}[!htb]
  \centering
  \includegraphics[width=.88\textwidth]{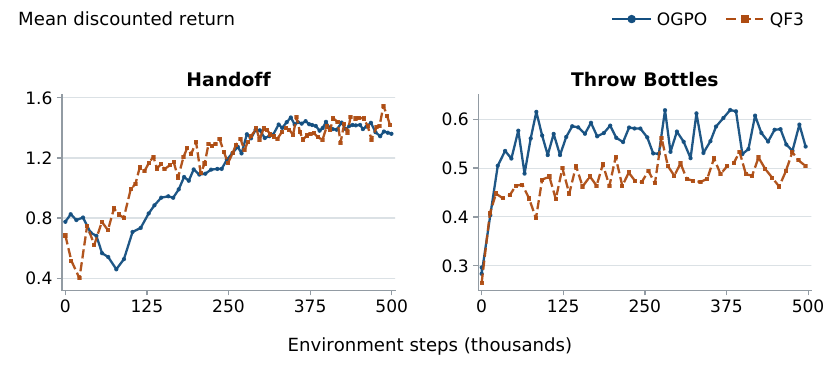}
  \caption{\textbf{QF3 vs.\ OGPO by environment steps.}
  Mean discounted return versus environment steps. Each curve shows
  one run per method and task, selected by step-weighted mean return over the
  500k-step budget. Each point averages 50 evaluation episodes.}
  \label{fig:flow-efficiency}
\end{figure}

On Handoff and Throw Bottles, QF3 and OGPO show similar overall learning
trends over the first 500k environment steps (Figure~\ref{fig:flow-efficiency}).

\section{Subgoal assignment when the policy switches across incomplete subtasks}
\label{app:long-episode}

As described in Section~\ref{sec:rlcoach-training-signals}, \name does not
impose a fixed execution order over semantic subtasks $\mathcal{G}$. Because
expressive multimodal policies frequently switch between valid subgoals, the VLM
identifies whichever subtask is actively attempted directly from the recorded
observations and independently verifies completion at the end of each segment.
Figure~\ref{fig:wallet-long-episode} illustrates this annotation on a 160s
real-world rollout of \textit{Take multiple credit cards out of a card holder}
($\mathcal{L} = \mathcal{G} = \{\text{extract}, \text{transport}, \text{flip}\}$).
Throughout the episode, the policy makes several aborted subtask attempts. For example, aborting an initial \texttt{extract} attempt to perform
a \texttt{flip} (0--18.9\,s), executing multiple consecutive \texttt{flip}
attempts around 58--75\,s and 115--145\,s, and interspersing unsuccessful
\texttt{extract} and \texttt{flip} retries before completing the final card
extraction and transport (145.1--156.9\,s). Every incomplete segment ends with
$r_t = 0$ as a standard non-terminal transition so TD updates bootstrap
continuously across mode switches, while verified completions receive $r_t = 1$.
Brief intervals where the active subtask is idle, occluded, or ambiguous are
marked \texttt{unclear}; transitions marked \texttt{unclear} are not sampled in
the batches for policy extraction.

\vspace{10pt}
\noindent\begin{minipage}{\linewidth}
  \centering
  \captionsetup{type=figure}%
  \includegraphics[width=\textwidth]{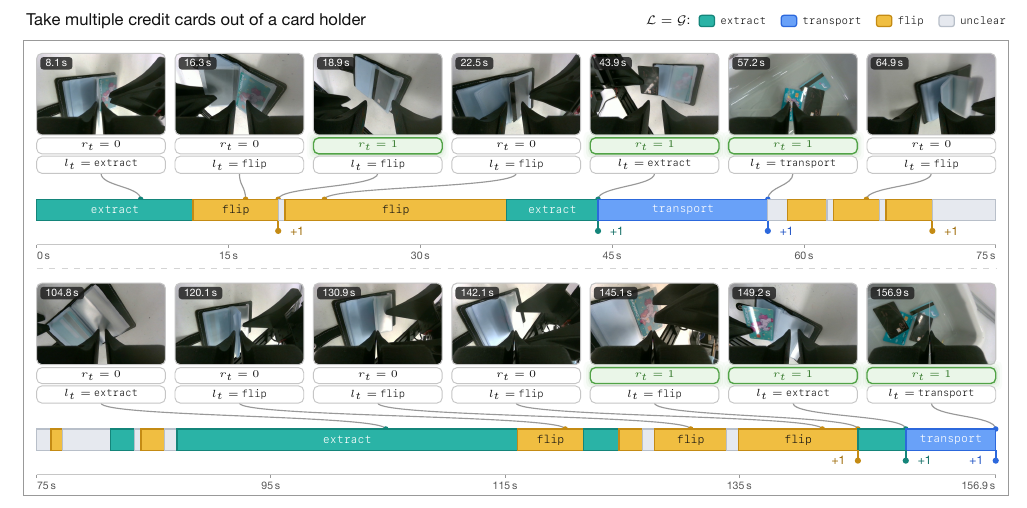}
  \caption{\textbf{VLM subtask segmentation and reward assignment during a long-horizon mode-switching rollout.}
  Annotated 156.9\,s real-world episode of \textit{Take multiple credit cards out
  of a card holder} ($\mathcal{L} = \mathcal{G}$), split across two timeline rows
  (top: 0--75\,s; bottom: 75--156.9\,s). Colored bars denote VLM-segmented subtask
  attempts (\texttt{extract}, \texttt{transport}, \texttt{flip}, or
  \texttt{unclear}), pins mark independently verified $+1$ milestone rewards, and
  callout thumbnails display representative observations with their assigned
  reward $r_t$ and critic state attribute $l_t$. Aborted attempts and mode
  switches remain non-terminal ($r_t = 0$), allowing off-policy TD learning to
  bootstrap cleanly across retries and recoveries, while transitions marked
  \texttt{unclear} are not sampled in batches for policy extraction.}
  \label{fig:wallet-long-episode}
\end{minipage}

\end{document}